\documentclass{article}
\usepackage{arxiv}
\usepackage{microtype}
\usepackage{hyphenat}

\makeatother
\usepackage{lmodern}

\usepackage{microtype}
\usepackage{hyperref}
\usepackage{url}
\usepackage{booktabs}
\usepackage{float} 
\usepackage{microtype}
\usepackage{caption}
\usepackage{subcaption}
\usepackage{hyperref}
\usepackage{url}
\usepackage{amsthm}
\usepackage{bm}
\usepackage{bbm}
\usepackage{booktabs}
\usepackage{textcomp}
\usepackage{amsmath,amssymb}
\let\LaTeXunderbrace\underbrace
\usepackage{mathabx}
\usepackage{mathabx}
\let\underbrace\LaTeXunderbrace
\DeclareMathSymbol{\braceld}{\mathord}{largesymbols}{"7A}
\DeclareMathSymbol{\bracerd}{\mathord}{largesymbols}{"7B}
\DeclareMathSymbol{\bracelu}{\mathord}{largesymbols}{"7C}
\DeclareMathSymbol{\braceru}{\mathord}{largesymbols}{"7D}
\usepackage{bbm}
\definecolor{darkblue}{rgb}{0, 0, 0.5}
\hypersetup{colorlinks=true, citecolor=darkblue, linkcolor=darkblue, urlcolor=darkblue}

\RequirePackage[T1]{fontenc}
\RequirePackage[tt=false, type1=true]{libertine}
\RequirePackage[varqu]{zi4}

\usepackage{etoolbox}
\usepackage{appendix}
\usepackage{etoc}
\usepackage{xspace}

\usepackage{amsthm}
\usepackage[ruled,vlined,linesnumbered]{algorithm2e}
\usepackage{hyperref}
\usepackage{xurl} 
\usepackage{booktabs}
\usepackage{enumitem}

\usepackage{tikz}
\usetikzlibrary{shapes.geometric, arrows.meta, positioning, calc, fit, backgrounds, patterns,patterns.meta,matrix, decorations.pathreplacing, decorations.pathmorphing,calc, 
                  shadows.blur, positioning}

\usepackage[normalem]{ulem}

\usepackage[capitalize,noabbrev]{cleveref}
\crefname{algocf}{Algorithm}{Algorithms}
\Crefname{algocf}{Algorithm}{Algorithms}
\usepackage{listings}
\lstdefinestyle{prompt}{
  basicstyle=\ttfamily\scriptsize,
  breaklines=true,
  breakatwhitespace=false,
  frame=single,
  backgroundcolor=\color{gray!8},
  rulecolor=\color{gray!40},
  xleftmargin=4pt,
  xrightmargin=4pt,
  aboveskip=4pt,
  belowskip=4pt,
  literate={—}{{---}}1,
}
\usepackage{amsthm}
\theoremstyle{plain}                                   \newtheorem{theorem}{Theorem}[section]
\newtheorem{proposition}[theorem]{Proposition}         \newtheorem{lemma}[theorem]{Lemma}
\newtheorem{corollary}[theorem]{Corollary}             \theoremstyle{definition}                              
           \theoremstyle{remark}                                  
\AddToHook{env/proposition/begin}{\crefalias{theorem}{proposition}}
\AddToHook{env/lemma/begin}{\crefalias{theorem}{lemma}}
\AddToHook{env/corollary/begin}{\crefalias{theorem}{corollary}}
\usepackage{mathtools}
\usepackage{multirow}                                  \usepackage{adjustbox}
\usepackage{pgfplots}
\usepackage{pgfplotstable}
\usepackage[section]{placeins}
\usepackage{wrapfig}                                   \usepackage{xcolor}
\pgfplotsset{compat=1.18}
  
\let\StandardEquationReference\eqref

\usepackage{amsmath,amsfonts,bm}

\def\eqref#1{equation~\ref{#1}}

\def\1{\bm{1}}

\DeclareMathAlphabet{\mathsfit}{\encodingdefault}{\sfdefault}{m}{sl}
\SetMathAlphabet{\mathsfit}{bold}{\encodingdefault}{\sfdefault}{bx}{n}

\newcommand{\E}{\mathbb{E}}

\DeclareMathOperator*{\argmax}{arg\,max}
\DeclareMathOperator*{\argmin}{arg\,min}

\let\eqref\StandardEquationReference

\definecolor{darkblue}{rgb}{0, 0, 0.5}
\hypersetup{colorlinks=true, citecolor=darkblue, linkcolor=darkblue, urlcolor=darkblue}
\usepackage{tikz}
\usetikzlibrary{arrows.meta, positioning, decorations.pathreplacing, calc, patterns}

\usepackage{tabularx}

\usepackage{fontawesome5}
\newcommand{\Corner}{CORNER}
\newcommand{\CornerFull}{CORNER-Full}
\newcommand{\Nodes}{\mathcal N}
\newcommand{\Parents}{\operatorname{pa}}
\newcommand{\Cost}{\operatorname{Cost}}
\newcommand{\pre}{\operatorname{pre}}
\newcommand{\rank}{\operatorname{rank}}
\newcommand{\Corr}{\operatorname{Corr}}
\newcommand{\FitLoss}{\mathcal L}
\newcommand{\Indicator}{\mathbf 1}

\definecolor{cornerred}{HTML}{8C1515}
\definecolor{tableblue}{HTML}{2A78D6}
\definecolor{textpurple}{HTML}{6250D6}
\definecolor{answerorange}{HTML}{EB6834}
\usepackage{colortbl}
\definecolor{exh}{HTML}{E3F5EE}
\definecolor{full}{HTML}{E6EFFB}
\definecolor{corner}{HTML}{FDEEE0}
\hypersetup{
  colorlinks=true,citecolor=darkblue,linkcolor=darkblue,urlcolor=darkblue,
  pdftitle={CORNER: Sample-Efficient Assignment of Language Models in Agentic Workflows},
  pdfauthor={Aymen Echarghaoui, Ramesh Johari, Emily Fox},
}
\graphicspath{{figures/}}
\usetikzlibrary{arrows.meta,positioning,calc,fit}

\DeclareRobustCommand{\stepnum}[1]{\tikz[baseline=(sn.base)]\node[circle, draw, line width=0.6pt, inner sep=0.7pt, font=\scriptsize\bfseries] (sn) {#1};}
\newcommand{\nd}[1]{\textbf{#1}}

\title{CORNER: Sample-Efficient Assignment of Language Models in Agentic Workflows}
\author{
  Aymen Echarghaoui\thanks{Correspondence to
  \href{mailto:aymen20@stanford.edu}{aymen20@stanford.edu}. Code:
  \url{https://github.com/AymenEcharghaoui/CORNER}}\\
  Department of Statistics\\
  Stanford University
  \And
  Ramesh Johari\\
  Department of Management\\
  Science and Engineering\\
  Stanford University
  \And
  Emily Fox\\
  Departments of Statistics\\
  and Computer Science\\
  Stanford University
}
\date{}

\begin{document}
\raggedbottom
\maketitle

\begin{abstract}
Agentic workflows decompose a problem into stages, each of
which can be run by a different language model. Using the most capable model at every stage can be too
costly and may not be warranted as a lower-cost model may be
sufficient for some stages. This motivates the search for a budget-aware assignment of models to
stages. With \(K\) stages and \(L+1\) models there are \((L+1)^K\) model assignments to consider,
and each must be run on many tasks to assess its quality. 
We ask how to find the best one within a cost budget.
A naive approach would enumerate all choices, but this is often too costly. We instead propose an approach, \Corner{}, that translates the search over \((L+1)^K\) model assignments to running only \(O(KL\log(KL))\) of them per task.
We focus on workflows that can be structured as a directed acyclic graph (DAG). Our key
insight is that
the quality of an assignment can be learned from the experience of other
assignments, so the qualities of assignments need not be estimated
independently. \Corner{} expresses the gain of an intermediate model at a stage as a learned fraction of
the gain of the most capable model, given by a Bayesian network on the
workflow's DAG. Although \Corner{} runs only \(O(KL\log(KL))\) assignments per task,
instead of \((L+1)^K\), it is able to predict the quality of every assignment from their
end-to-end performance alone. On
text-to-SQL, financial question answering and software engineering, 
\Corner{} chooses
assignments as good as those of evaluating every assignment, with about \(4\) to
\(8\times\) fewer runs, when considering models differing in capability.
On synthetic workflows with \(20\) stages, \Corner{} yields about \(10^{11}\times\) fewer runs.

\end{abstract}

\section{Introduction}
\label{sec:introduction}

Many applications of language models are now built as agentic workflows: the
problem is broken down into stages, and each stage is done by an agent powered by
a language model \citep{yao2022,khattab2023,hu2025adas}. For example, a software
engineering workflow first finds the file to edit, then the lines, and then
writes the patch \citep{xia2024agentless}, and answering a question about a
financial report may require reading a table, extracting a fact from text, and
combining the two. Different stages can use different language models. Using the most
capable model at every stage usually performs best, but it can be prohibitively
costly, and some stages do not justify the cost since simpler models perform sufficiently well. 

We focus on workflows that can be structured as a directed acyclic graph
(DAG) of stages. We define an assignment as a map that
assigns one model to each stage, and we consider the task of efficiently searching over assignments to understand the performance vs compute tradeoff. We measure the performance of an assignment end to end, by a score
on the final output of the workflow for each task. The score can be verifiable,
such as correctness against a ground truth or passing unit tests, or
non-verifiable, such as the rating of an LLM judge or a learned reward model.
To get a good estimate of the performance of an
assignment, we need to run it on many example tasks, for instance many different
questions, and average its scores. With $K$ stages and $L+1$ models, there are
$(L+1)^K$ assignments, about $10$ million for $10$ stages and $5$ models, so
the exhaustive evaluation approach of running every assignment on many tasks is far too costly. We ask:
\begin{center}
\emph{How can we find the best assignment within a cost budget\\
without running every assignment?}
\end{center}

\begin{figure}[t]
\centering
\includegraphics[width=\linewidth]{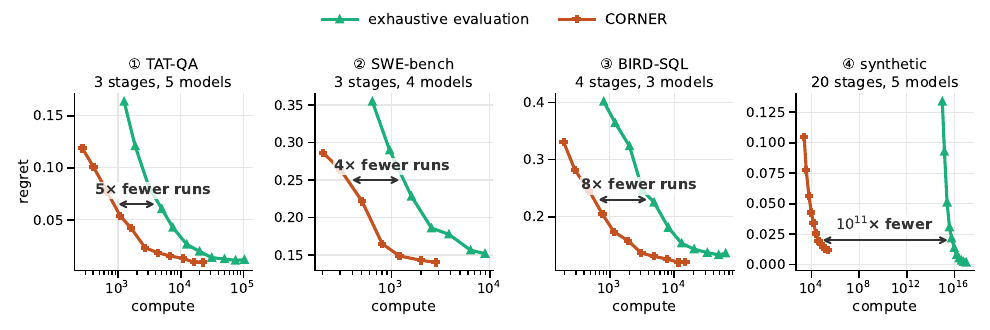}
\caption{\textbf{\Corner{} finds good assignments with far fewer runs.} Regret
of the assignment chosen within a cost budget (lower is better) against
compute, the number of runs. Exhaustive evaluation runs every assignment on
the same $M$ tasks. \Corner{} runs only a few assignments on each task. Each point is one value of $M$. \stepnum{1}--\stepnum{3} On three benchmarks,
\Corner{} reaches the same regret as exhaustive evaluation with about
$5\times$, $4\times$ and $8\times$ fewer runs. \stepnum{4} On a synthetic
workflow with $20$ stages and $5$ models, \Corner{} reaches the same
regret as exhaustive evaluation with about $10^{11}\times$ fewer runs.
Details are in \cref{app:summary}.}
\label{fig:summary}
\end{figure}

More precisely, for a fixed number of $M$ tasks, exhaustive evaluation runs
every assignment on these same $M$ tasks and estimates the quality of each
assignment by its mean score on them.
Define a run as one execution of one assignment of models to stages on one task, and the compute as
the number of runs.
Exhaustive evaluation therefore needs $M(L+1)^K$ runs, so at a given
compute $C$, it can only afford to consider $M=C/(L+1)^K$ tasks. And, although its estimates are unbiased, their variance grows as the number of tasks shrinks.
A shortcoming of the direct approach of exhaustive evaluation is that it estimates each assignment's quality only from its own
runs, so nothing it has learned about other related assignments is leveraged.
\citet{james1961} showed that when many related quantities are estimated at
once, sharing information across them is more accurate than estimating each one
separately, trading a small bias for a large reduction in
variance. \citet{efron2010} calls this learning from the experience of
others. To more efficiently explore the space of assignments, we make the same trade and learn about many assignments from the runs of
only a few at the cost of required modeling assumptions.

Our proposed \Corner{} algorithm learns from the experience of other assignments by modeling how
intermediate models compare with the two ends of the model ladder. Define the \emph{corners} of the search space as the
assignments in which every stage uses either the least capable or the most capable
model (\cref{fig:overview}). With $K$ stages there are $2^K$ corners, as compared to
$(L+1)^K$ assignments. An intermediate model usually performs somewhere between
the least capable and the most capable model. We therefore model the gain of
switching one stage from the least capable model to an intermediate model as a fraction
of the gain of switching it to the most capable model. This fraction depends on
the stage, on its model's attributes and on the stages that feed into it. We model this through a set of latent variables, one per stage, whose distribution is learned from the end-to-end scores. Every run then informs the prediction of many assignments. To
turn these fractions into a prediction for every assignment, \Corner{} uses a
Bayesian network over these variables that follows the graph of the workflow (\cref{sec:method}).

In order to fit these fractions, \Corner{} does not need to run every corner, let alone every assignment. It samples a few permutations of the stages (\cref{fig:overview}-\stepnum{1}), and for each
permutation it walks from the least capable model everywhere to the most capable
model everywhere, switching one stage at a time in the order of the permutation.
In addition to considering the swap of the least capable model for the most capable, at each switch, it also runs that stage with each intermediate model, which gives
exactly the gains needed to fit the fractions. Each permutation traces a path
through the grid of model choices and runs $KL+1$ assignments
(\cref{fig:overview}-\stepnum{1},\stepnum{2}). To predict the quality of an assignment, \Corner{} also needs the gains
of the corners. Rather than measuring all $2^K$ of them, it reuses the runs
along the paths, which fit the fractions, to estimate the Shapley value of each
stage \citep{shapley1953,castro2009polynomial}: the gain of switching that stage from
the least capable to the most capable model, averaged over random orders of the
stages. \Corner{} then estimates the gain of each corner as the sum of the
Shapley values of the stages it switches. Only $O(\log(KL))$ permutations are needed, so
\Corner{} runs $O(KL\log(KL))$ assignments per task instead of $(L+1)^K$
(\cref{sec:analysis}). 

On real workflows, \Corner{} reaches the regret of exhaustive evaluation with
several times fewer runs, where each run evaluates one assignment on one task. In particular, we evaluate \Corner{} on three benchmarks, financial question
answering, software engineering and text-to-SQL, with seven ladders of models
that differ in size, reasoning effort or family (\cref{sec:experiments}). To
reach the same regret, \Corner{} needs about $5\times$ fewer runs than
exhaustive evaluation on question answering (TAT-QA), $4\times$ on software engineering (SWE-bench) and $8\times$ on text-to-SQL (BIRD-SQL) (\stepnum{1}--\stepnum{3} in \cref{fig:summary}). The gain also holds on the other ladders, except the one in which the three models are of similar size but different families, where \Corner{} performs similarly to exhaustive evaluation.

The gap grows with the size of the workflow. On synthetic workflows with up to
$20$ stages and $9$ models, the compute that exhaustive evaluation needs grows
like $(L+1)^K$, while that of \Corner{} grows slowly with $K$ and $L$
(\cref{sec:synthetic}). With $20$ stages and $5$ models, \Corner{} reaches the
same regret with about $10^{11}\times$ fewer runs (\stepnum{4} in
\cref{fig:summary}).

Our contributions are:
\begin{itemize}[leftmargin=*,itemsep=2pt]
\item We propose \Corner{}, which predicts the quality of every assignment of an
agentic workflow from the runs of a few assignments. It models the gain of an
intermediate model at a stage as a learned fraction of the gain of the most
capable model (\cref{sec:method}).
\item We show that this model can be fitted from end-to-end performance alone with
$O(KL\log(KL))$ assignments per task instead of $(L+1)^K$, and we bound the
prediction error and the regret of the chosen assignment
(\cref{sec:method,sec:analysis}).
\item On three benchmarks with seven model ladders, \Corner{} reaches the regret
of exhaustive evaluation with several times fewer runs, and on synthetic
workflows with $20$ stages with about $10^{11}\times$ fewer runs
(\cref{sec:experiments}).
\end{itemize}

\section{Problem setup}
\label{sec:setup}

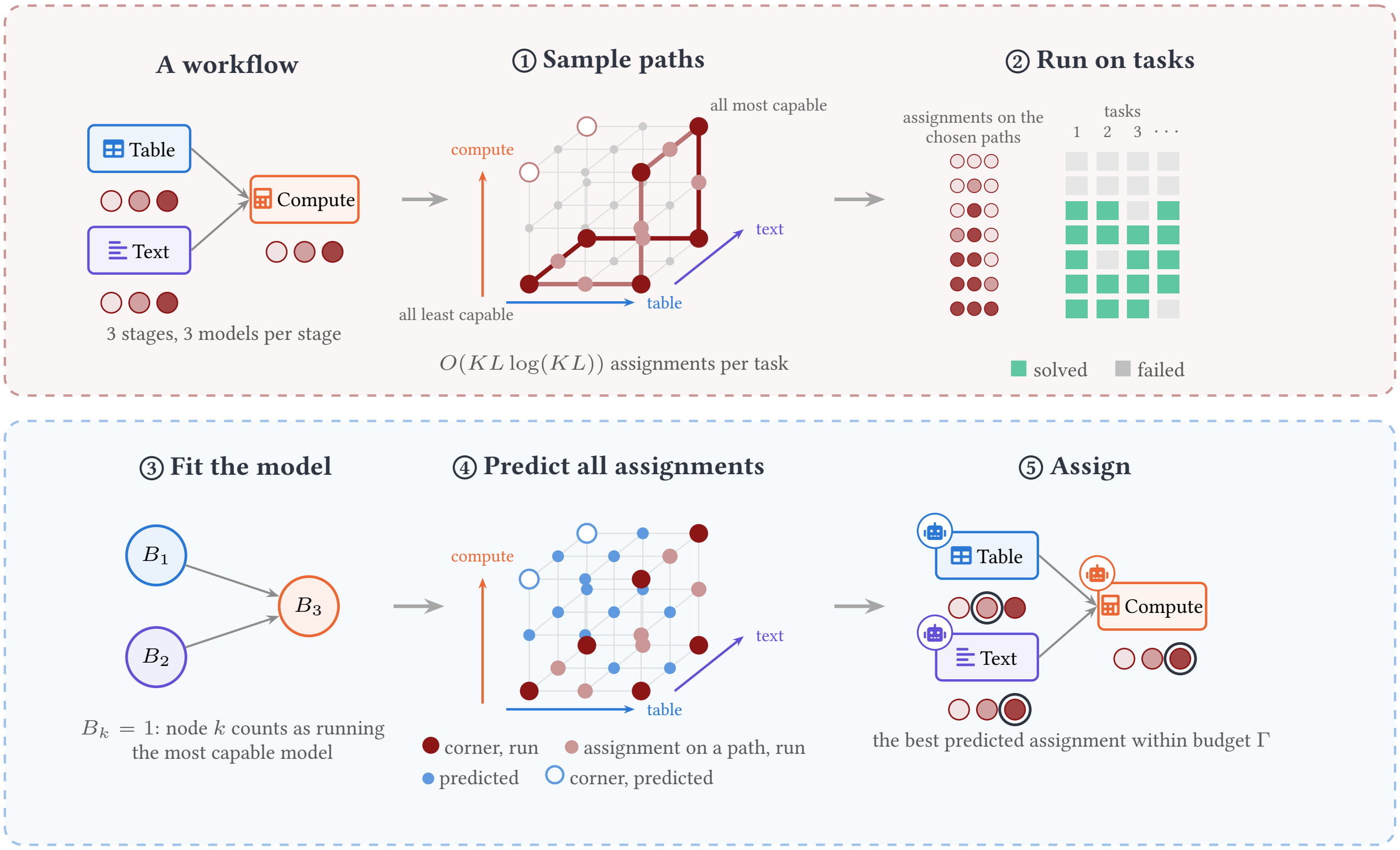
\begin{figure}[t]
\centering
\definecolor{good}{HTML}{1BAF7A}\definecolor{ink}{HTML}{2E3440}
\colorlet{fOne}{cornerred!12}\colorlet{fTwo}{cornerred!40}\colorlet{fThree}{cornerred!80}
\colorlet{fPred}{tableblue!75}
\tikzset{
  fnode/.style={rounded corners=2pt, draw=#1, line width=0.8pt, fill=#1!8, minimum width=12mm, minimum height=5.5mm, font=\scriptsize, inner sep=1pt},
  fedge/.style={-{Stealth[length=1.5mm]}, line width=0.7pt, black!45},
  fdot/.style={circle, draw=cornerred, line width=0.5pt, fill=#1, inner sep=0pt, minimum size=2.4mm},
  fring/.style={circle, draw=ink, line width=0.9pt, inner sep=0pt, minimum size=3.6mm},
  fworker/.style={circle, draw=#1, line width=0.6pt, fill=white, inner sep=0.7pt, font=\tiny},
  fcube/.style={x={(6.6mm,0mm)}, y={(3.4mm,2.7mm)}, z={(0mm,6.6mm)}},
  fstep/.style={font=\small\bfseries, text=ink, anchor=south},
  fnum/.style={circle, draw=ink, line width=0.7pt, inner sep=0.6pt, font=\scriptsize\bfseries, text=ink},
  flow/.style={-{Stealth[length=2.4mm]}, line width=1.2pt, black!35},
  fnote/.style={font=\scriptsize, text=black!65, align=center},
  bit/.style={circle, draw=#1, line width=0.9pt, fill=#1!10, inner sep=0pt, minimum size=7mm, font=\scriptsize},
  band/.style={rounded corners=6pt, draw=#1!45, dashed, line width=0.8pt, fill=#1!4},
}
\newcommand{\fstephead}[3]{\node[fstep] at (#2) {\tikz[baseline=(n.base)]\node[fnum] (n) {#1}; #3};}
\newcommand{\fgrid}{
  \foreach \u in {0,1,2} \foreach \v in {0,1,2} {
    \draw[black!12] (0,\u,\v) -- (2,\u,\v); \draw[black!12] (\u,0,\v) -- (\u,2,\v); \draw[black!12] (\u,\v,0) -- (\u,\v,2);}
  \draw[tableblue, line width=0.8pt, -{Stealth[length=1.3mm]}] (0,-0.8,0) -- (2.3,-0.8,0) node[right, font=\tiny] {table};
  \draw[textpurple, line width=0.8pt, -{Stealth[length=1.3mm]}] (2.6,0,0) -- (2.6,2.4,0) node[right, font=\tiny] {text};
  \draw[answerorange, line width=0.8pt, -{Stealth[length=1.3mm]}] (-0.55,-0.55,0) -- (-0.55,-0.55,2.25) node[above, font=\tiny] {compute};}
\def\fcorners{(0,0,0), (0,2,0), (2,2,0), (2,2,2), (2,0,0), (2,0,2)}
\def\fswaps{(0,1,0), (1,2,0), (2,2,1), (1,0,0), (2,0,1), (2,1,2)}
\def\fother{(0,0,2), (0,2,2)}
\newcommand{\fworkflow}[3]{
  \node[fnode=tableblue] (t) at (-2,13) {\textcolor{tableblue}{\faTable}\ Table};
  \node[fnode=textpurple] (x) at (-2,1) {\textcolor{textpurple}{\faAlignLeft}\ Text};
  \node[fnode=answerorange] (c) at (17.5,7) {\textcolor{answerorange}{\faCalculator}\ Compute};
  \draw[fedge] (t.east) -- (c.west); \draw[fedge] (x.east) -- (c.west);
  \foreach \n/\pick in {t/#1, x/#2, c/#3} {\foreach \l/\f in {0/fOne,1/fTwo,2/fThree}
      \node[fdot=\f] (\n\l) at ($(\n.south)+(-3.3+3.3*\l,-3.3)$) {};
    \ifnum\pick>-1 \node[fring] at (\n\pick) {};\fi}}
\resizebox{\linewidth}{!}{
\begin{tikzpicture}[x=1mm, y=1mm]
\node[band=cornerred, minimum width=164mm, minimum height=46mm, anchor=north west] at (-12,30) {};
\begin{scope}[shift={(6,0)}]
  \node[fstep] at (8,20.5) {A workflow};
  \fworkflow{-1}{-1}{-1}
  \node[fnote] at (8,-9) {3 stages, 3 models per stage};
\end{scope}
\draw[flow] (35,7) -- (40.5,7);
\begin{scope}[shift={(50,-3)}]
  \fstephead{1}{9,23.5}{Sample paths}
  \begin{scope}[fcube]
    \fgrid
    \foreach \i in {0,1,2} \foreach \j in {0,1,2} \foreach \k in {0,1,2} \fill[black!20] (\i,\j,\k) circle (0.5mm);
    \draw[cornerred, line width=1.5pt, line join=round] (0,0,0) -- (0,2,0) -- (2,2,0) -- (2,2,2);
    \draw[cornerred!60, line width=1.5pt, line join=round] (0,0,0) -- (2,0,0) -- (2,0,2) -- (2,2,2);
    \foreach \p in \fother {\fill[white] \p circle (1.1mm); \draw[cornerred!55, line width=0.6pt] \p circle (1.1mm);}
    \foreach \p in \fswaps \fill[cornerred!45] \p circle (0.9mm);
    \foreach \p in \fcorners \fill[cornerred] \p circle (1.1mm);
    \node[font=\tiny, text=black!60, anchor=north east, inner sep=0.5pt] at ($(-0.55,-0.55,0)+(0.8,-0.4)$) {all least capable};
    \node[font=\tiny, text=black!60, anchor=south west] at (2,2,2) {all most capable};
  \end{scope}
  \node[fnote] at (10,-9.5) {$O(KL\log(KL))$ assignments per task};
\end{scope}
\draw[flow] (86,7) -- (92,7);
\begin{scope}[shift={(100,0)}]
  \fstephead{2}{17,20.5}{Run on tasks}
  \node[font=\tiny, text=black!60] at (2.4,16.5) {assignments on the};
  \node[font=\tiny, text=black!60] at (2.4,14.2) {chosen paths};
  \foreach \q in {1,2,3} \node[font=\tiny, text=black!60] at ({11+3.6*\q},15) {\q};
  \node[font=\tiny, text=black!60] at ({11+3.6*4},15) {$\cdots$};
  \node[font=\tiny, text=black!60] at (20,17.5) {tasks};
  \foreach \a/\b/\cc/\s [count=\i from 0] in {0/0/0/0110, 0/1/0/0111, 0/2/0/1101, 1/2/0/1111, 2/2/0/1011, 2/2/1/1111, 2/2/2/1110} {
    \pgfmathsetmacro\yy{11.5-2.9*\i}
    \foreach \l [count=\m from 0] in {\a,\b,\cc} {
      \ifcase\l \colorlet{ff}{fOne}\or \colorlet{ff}{fTwo}\or \colorlet{ff}{fThree}\fi
      \fill[ff] ({0.5+2*\m},\yy) circle (0.8mm); \draw[cornerred, line width=0.3pt] ({0.5+2*\m},\yy) circle (0.8mm);}
    \foreach \q in {1,2,3,4} {
      \pgfmathtruncatemacro\bitv{mod(floor(\s/10^(4-\q)),10)}
      \ifnum\bitv=1 \colorlet{cc}{good!70}\else \colorlet{cc}{black!10}\fi
      \fill[cc] ({11+3.6*\q-1.3},{\yy-1.1}) rectangle ++(2.6,2.2);}
  }
  \node[fnote] at (17,-13) {\textcolor{good!70}{$\blacksquare$} solved \quad \textcolor{black!25}{$\blacksquare$} failed};
\end{scope}
\node[band=tableblue, minimum width=164mm, minimum height=50mm, anchor=north west] at (-12,-19) {};
\begin{scope}[shift={(6,-48)}]
  \fstephead{3}{9,20.5}{Fit the model}
  \node[bit=tableblue] (b1) at (0,13) {$B_1$};
  \node[bit=textpurple] (b2) at (0,1) {$B_2$};
  \node[bit=answerorange] (b3) at (18,7) {$B_3$};
  \draw[fedge] (b1) -- (b3); \draw[fedge] (b2) -- (b3);
  \node[fnote] at (9,-9) {$B_k=1$: node $k$ counts as running\\the most capable model};
\end{scope}
\draw[flow] (34,-41) -- (40,-41);
\begin{scope}[shift={(50,-51)}]
  \fstephead{4}{9,23.5}{Predict all assignments}
  \begin{scope}[fcube]
    \fgrid
    \foreach \i in {0,1,2} \foreach \j in {0,1,2} \foreach \k in {0,1,2} \fill[fPred] (\i,\j,\k) circle (0.7mm);
    \foreach \p in \fother {\fill[white] \p circle (1.1mm); \draw[fPred, line width=0.8pt] \p circle (1.1mm);}
    \foreach \p in \fswaps \fill[cornerred!45] \p circle (0.9mm);
    \foreach \p in \fcorners \fill[cornerred] \p circle (1.1mm);
  \end{scope}
  \node[fnote, align=left] at (10,-8.5) {
    \tikz\fill[cornerred] (0,0) circle (1.0mm); corner, run \quad
    \tikz\fill[cornerred!45] (0,0) circle (0.8mm); assignment on a path, run\\[0.4mm]
    \tikz\fill[fPred] (0,0) circle (0.7mm); predicted \quad
    \tikz\draw[fPred, line width=0.8pt] (0,0) circle (1.0mm); corner, predicted};
\end{scope}
\draw[flow] (86,-41) -- (92,-41);
\begin{scope}[shift={(106,-48)}]
  \fstephead{5}{8,20.5}{Assign}
  \fworkflow{1}{2}{2}
  \foreach \n/\cc/\up in {t/tableblue/0, x/textpurple/0, c/answerorange/1.0} \node[fworker=\cc] at ([yshift=\up mm]\n.north west) {\textcolor{\cc}{\faRobot}};
  \node[fnote] at (8,-9) {the best predicted assignment within budget $\Gamma$};
\end{scope}
\end{tikzpicture}}
\caption{\textbf{\Corner{}.} A workflow with three stages and three models
per stage has $27$ assignments. \stepnum{1} \Corner{} samples a few paths from the
least capable model everywhere to the most capable model everywhere.
\stepnum{2} It runs
only the assignments on these paths, each on many tasks. \stepnum{3} From their scores, it fits a latent
model that predicts each assignment as a mix of corners, with weights that
depend on each stage, its model's attributes and the stages upstream. \stepnum{4} The fitted model predicts the quality of every
assignment. \stepnum{5} \Corner{} chooses the assignment with the best predicted
quality within the budget $\Gamma$.}
\label{fig:overview}
\end{figure}

We model a workflow as a directed acyclic graph
$\mathcal G=(\Nodes,E)$ with one node per stage, nodes $\Nodes=\{1,\ldots,K\}$ and directed edges $E$.
The parents of node $k$ are
$\Parents(k)=\{j\in\Nodes:(j,k)\in E\}$.
In the running example of \cref{fig:overview}, node 1 reads the table,
node 2 reads the text, and node 3 computes the answer. The edges are
$(1,3)$ and $(2,3)$, so $\Parents(3)=\{1,2\}$.
A model ladder $m_0,\ldots,m_L$, with $L\ge2$, goes from the least capable to the most
capable model. The least capable model, $m_0$, is usually the cheapest, and the most capable model, $m_L$, is usually the costliest. We equate the two and use the terms interchangeably throughout.

An assignment $a\in\{0,\ldots,L\}^K$ assigns model $m_{a_k}$ to node $k$.
When the workflow runs on a task, each node takes the outputs of its
parents as input. For example, the assignment $a=(0,0,2)$ runs $m_0$ on nodes 1 and 2 and
$m_2$ on node 3. Node 3 takes node 1's output, which is the values read
from the table using $m_0$, and node 2's output, which is the values read from the
text using $m_0$, and computes the answer using $m_2$.
In this paper, the goal is to find one budget-aware assignment within 
a given workflow $\mathcal G$ for deployment across many future tasks.

To assess the quality of an assignment, we need to 
consider its performance on example tasks from the workflow $\mathcal G$. 
For a task drawn from a distribution $\mathcal D$, let
$Z(a)\in[0,1]$ be the final score of assignment $a$'s execution. Define the quality of an 
assignment $a$ as
\begin{equation}
Q(a)=\E[Z(a)],
\label{eq:quality}
\end{equation}
where the expectation is taken over the task distribution and over the stochastic
decoding of the LLMs. We estimate $Q(a)$ on $M$ tasks as $\widehat Q(a)=\frac1M\sum_{j=1}^M Z_j(a)$.

Let $\Cost(a)$ be the cost of running assignment $a$, for example in dollars
or in floating-point operations. Under a budget $\Gamma$, the best assignment is
\begin{equation}
a_\Gamma^\star\in\argmax_{\substack{a\in\{0,\ldots,L\}^K}}Q(a) \quad \text{s.t.} \quad \Cost(a)\le\Gamma.
\label{eq:target-route}
\end{equation}

With $L+1$ models and $K$ nodes, there are $(L+1)^K$ assignments to consider.
We call compute the number of runs, where one run is an
execution of one assignment on one task. Compute grows with both the number
of assignments we run and the number of tasks per assignment used to 
estimate $Q(a)$. For instance,
exhaustive evaluation, which runs every assignment on the same $M$ tasks, needs
$M(L+1)^K$ runs. We therefore distinguish two quantities: the budget $\Gamma$ on
the cost of the chosen assignment that will be used for all downstream 
tasks in a workflow $\mathcal G$, and the compute $C$ we can spend on runs
to choose this assignment.

\section{CORNER}
\label{sec:method}

Can the runs of a few assignments tell us how good every assignment is? That is the ambition of \Corner{}, which we
develop in three subsections (\cref{fig:overview}). \Cref{sec:latent} predicts
every assignment as a mixture of the corners, \cref{sec:fitting} fits this
model from the assignments along a few sampled permutations, and
\cref{sec:prediction} uses it to choose an assignment within the budget.

\subsection{The latent model}
\label{sec:latent}

For a subset $S\subseteq\Nodes$, define the corner assignment
\begin{equation}
a^S_k=\begin{cases}L,&k\in S,\\0,&k\notin S.\end{cases}
\label{eq:corner-route}
\end{equation}
Its upgraded nodes (those using the costly model $m_L$) are exactly those in $S$. Define the gain of an assignment $a$ over $a^\varnothing$, which runs the
least capable model everywhere, as:
\begin{equation}
G(a)=Q(a)-Q(a^\varnothing).
\label{eq:game}
\end{equation}

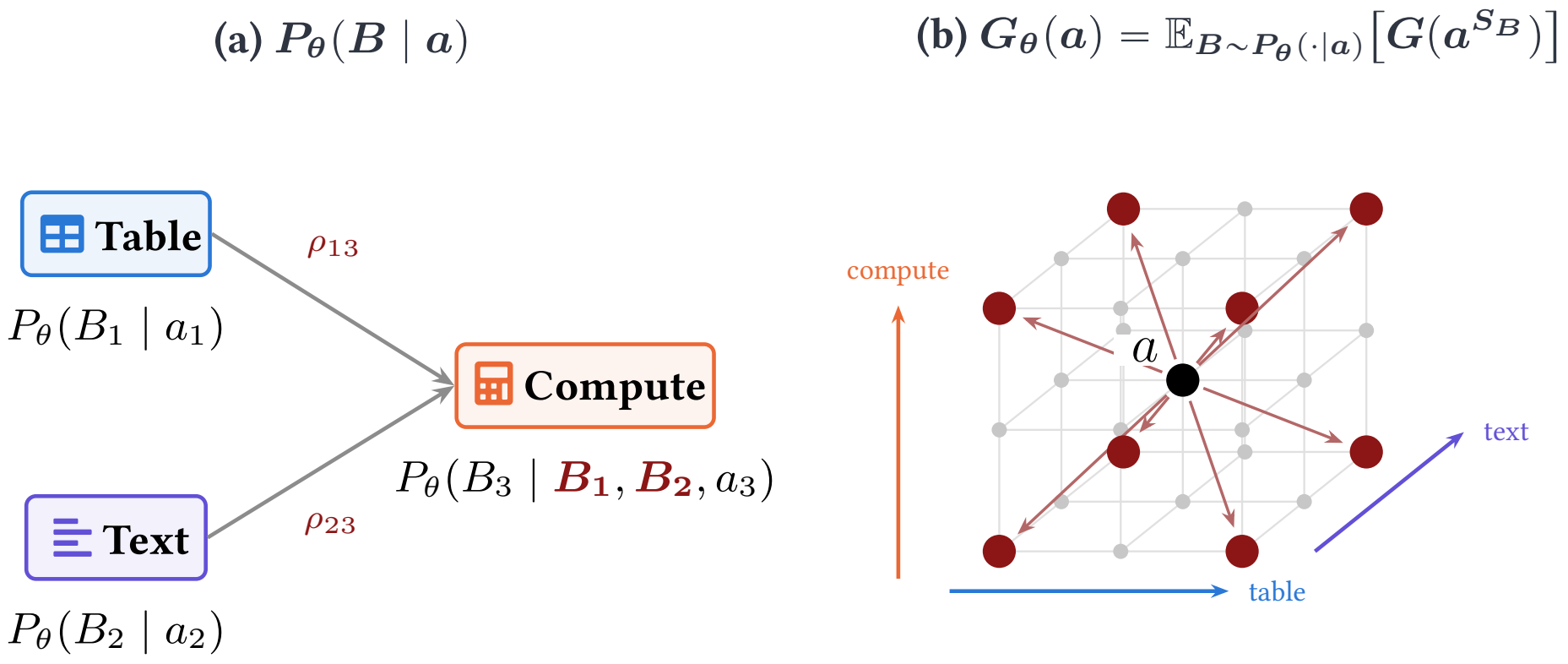
\begin{figure}[t]
\centering
\definecolor{ink}{HTML}{2E3440}\colorlet{bOne}{cornerred}\colorlet{bZero}{black!55}
\resizebox{0.75\linewidth}{!}{
\begin{tikzpicture}[x=1mm, y=1mm,
gnode/.style={rounded corners=2pt, draw=#1, line width=0.8pt, fill=#1!8, minimum width=13mm, minimum height=6mm, font=\small, inner sep=1.5pt, align=center},
  gedge/.style={-{Stealth[length=1.6mm]}, line width=0.8pt, black!45},
  gcube/.style={x={(8.8mm,0mm)}, y={(4.5mm,3.6mm)}, z={(0mm,8.8mm)}},
  gtitle/.style={font=\small\bfseries, text=ink, anchor=south},
  gout/.style={rounded corners=3pt, draw=#1, line width=0.8pt, fill=#1!6, minimum width=24mm, minimum height=9mm, font=\small, align=center}][x=1mm, y=1mm]
\begin{scope}[shift={(0,0)}]
  \node[gtitle] at (16,24) {(a) $\boldsymbol{P_\theta(B\mid a)}$};
  \node[gnode=tableblue] (t1) at (0,13) {\textcolor{tableblue}{\faTable}\ \textbf{Table}};
  \node[gnode=textpurple] (t2) at (0,-9) {\textcolor{textpurple}{\faAlignLeft}\ \textbf{Text}};
  \node[gnode=answerorange] (t3) at (34,2) {\textcolor{answerorange}{\faCalculator}\ \textbf{Compute}};
  \draw[gedge] (t1.east) -- node[pos=0.3, above right=0.2mm, font=\scriptsize, text=cornerred] {$\rho_{13}$} (t3.west);
  \draw[gedge] (t2.east) -- node[pos=0.3, below right=0.2mm, font=\scriptsize, text=cornerred] {$\rho_{23}$} (t3.west);
  \node[anchor=north, font=\footnotesize] at ([yshift=-0.8mm]t1.south) {$P_\theta(B_1\mid a_1)$};
  \node[anchor=north, font=\footnotesize] at ([yshift=-0.8mm]t2.south) {$P_\theta(B_2\mid a_2)$};
  \node[anchor=north, font=\footnotesize] at ([yshift=-0.8mm]t3.south) {$P_\theta(B_3\mid \textcolor{cornerred}{\boldsymbol{B_1}},\textcolor{cornerred}{\boldsymbol{B_2}},a_3)$};
\end{scope}
\begin{scope}[shift={(64,-10)}]
  \node[gtitle] at (17,34) {(b) $\boldsymbol{G_\theta(a)=\E_{B\sim P_\theta(\cdot\mid a)}\bigl[G(a^{S_B})\bigr]}$};
  \begin{scope}[gcube]
    \foreach \u in {0,1,2} \foreach \v in {0,1,2} {
      \draw[black!12] (0,\u,\v) -- (2,\u,\v); \draw[black!12] (\u,0,\v) -- (\u,2,\v); \draw[black!12] (\u,\v,0) -- (\u,\v,2);}
    \foreach \i in {0,1,2} \foreach \j in {0,1,2} \foreach \k in {0,1,2} \fill[black!22] (\i,\j,\k) circle (0.55mm);
    \foreach \i in {0,2} \foreach \j in {0,2} \foreach \k in {0,2} {
      \draw[cornerred!65, line width=0.6pt, -{Stealth[length=1.3mm]}, shorten <=1.6mm, shorten >=1.8mm] (1,1,1) -- (\i,\j,\k);
      \fill[cornerred] (\i,\j,\k) circle (1.2mm);}
    \fill[black] (1,1,1) circle (1.2mm);
    \node[font=\normalsize, anchor=south east, fill=white, inner sep=0.8pt] at ($(1,1,1)+(-1.4mm,1.0mm)$) {$a$};
    \draw[tableblue, line width=0.8pt, -{Stealth[length=1.3mm]}] (0,-0.8,0) -- (2.3,-0.8,0) node[right, font=\tiny] {table};
    \draw[textpurple, line width=0.8pt, -{Stealth[length=1.3mm]}] (2.6,0,0) -- (2.6,2.4,0) node[right, font=\tiny] {text};
    \draw[answerorange, line width=0.8pt, -{Stealth[length=1.3mm]}] (-0.55,-0.55,0) -- (-0.55,-0.55,2.25) node[above, font=\tiny] {compute};
  \end{scope}
\end{scope}
\end{tikzpicture}}
\caption{Latent indicators on the running example. (a) The distribution of $B$ follows the DAG:
each $B_k$ depends on the model at node $k$ and on the indicators of its
parents, through the weights $\rho_{jk}$. (b) An assignment $a$ with
intermediate models is predicted as a mixture of the corners, weighted
by $P_\theta(b\mid a)$.}
\label{fig:latent}
\end{figure}

Exhaustive evaluation estimates each gain $G(a)$ only from the runs of assignment $a$. The goal of \Corner{} is to share information across assignments \citep{james1961,efron2010}, so that each assignment learns from the experience of the others. \Corner{} does so through a mixture model with latent variables, whose parameter $\theta$ is common to all assignments. Concretely, for an assignment $a$, the latent variables are binary indicators $B=(B_k)_{k\in\Nodes}$ that capture that with some probability assignment $a$ behaves like the corner assignment $a^{S_B}$, where $S_B=\{k\in\Nodes:B_k=1\}$. We model $B$ as a random vector on $\{0,1\}^K$ drawn from a parameterized distribution
$P_\theta(\cdot\mid a)$ that depends on the assignment $a$.

As such, a key question is how to model $P_\theta(B\mid a)$. Intuitively, the quality of the output of node $k$ depends, among other factors, on the quality of the outputs of its parents, the model used at node $k$ and its attributes, and the node itself. For instance, in the running example, node 3 can only compute a correct answer if nodes 1 and 2 pass it the right values from the table and the text. We therefore give each $B_k$ its own conditional distribution, given the indicators $B_{\Parents(k)}$ of its parents and the model $a_k$ at node $k$ (\cref{fig:latent}a), which gives
\begin{equation}
P_\theta(B\mid a)=\prod_{k\in\Nodes}
P_\theta\bigl(B_k\mid B_{\Parents(k)},a_k\bigr),
\label{eq:factorization}
\end{equation}
so $P_\theta(\cdot\mid a)$ is a Bayesian network on the DAG.
Each parent $j$ of node $k$ passes one bit of information: $B_j=1$ or
$0$.

It remains to specify each conditional distribution. Since $B_k$ is binary, a natural choice is a logistic model with one term for each factor above: the node itself, the attributes of its model, and the state of its parents. For an intermediate model $m_\ell$, with $0<\ell<L$, we model
\begin{equation}
P_\theta\bigl(B_k=1\mid B_{\Parents(k)}=c,\,a_k=\ell\bigr)
=\sigma\!\Bigl(\alpha_k+\beta_k^\top x_\ell
+\sum_{j\in\Parents(k)}\rho_{jk}c_j\Bigr)
\quad\text{for all } c\in\{0,1\}^{\Parents(k)},
\label{eq:conditional}
\end{equation}
where $x_\ell$ are features of $m_\ell$, such as log active parameters,
a benchmark score or the reasoning effort. These features
let $P_\theta$ use what practitioners already know about the
intermediate LLMs $m_1,\ldots,m_{L-1}$.\footnote{In practice, LLMs are often
assigned to nodes from such knowledge: a node that writes code gets an LLM with
a high coding benchmark score, and a node that must follow a strict output
format gets an LLM with a high instruction-following score.} In
\eqref{eq:conditional}, 
$\beta_k$ says how much each model feature $x_\ell$
matters at node $k$, so two LLMs with similar features are expected to
behave similarly at that node.

For the LLMs $m_0$ and $m_L$, we impose the boundary conditions,
independently of the parents' state $c$,
\begin{equation}
\begin{aligned}
P_\theta\bigl(B_k=1\mid B_{\Parents(k)}=c,\,a_k=0\bigr)&=0,\\
P_\theta\bigl(B_k=1\mid B_{\Parents(k)}=c,\,a_k=L\bigr)&=1.
\end{aligned}
\label{eq:endpoints}
\end{equation}

Averaging the corner gains over $B$ then yields
our prediction $G_\theta(a)$ of the true gain $G(a)$
(\cref{fig:latent}b), defined as
\begin{equation}
G_\theta(a)=\E_{B\sim P_\theta(\cdot\mid a)}\bigl[G(a^{S_B})\bigr]
=\sum_{b\in\{0,1\}^K}P_\theta(b\mid a)\,G(a^{S_b}).
\label{eq:mixture}
\end{equation}
Under a corner $a^S$, the boundary conditions fix $B$ so that $S_B=S$. It follows that
$G_\theta(a^S)=G(a^S)$ for every $\theta$. The latent model is thus exact at the corners.

To enable sharing of information across assignments, we need to infer the parameters
\[
\theta=\bigl(\{\alpha_k,\beta_k\}_{k\in\Nodes},\,\{\rho_{jk}\}_{(j,k)\in E}\bigr).
\]
Note that the indicator vector $B$ needed to directly learn $\theta$ is latent and never observed. The only observed quantities
are the scores $Z(a)$ of the assignments we choose to run. Next, we derive an
estimable identity that relates $\theta$ to these scores.

\subsection{Fitting from sampled paths}
\label{sec:fitting}

For $k\notin S$ and $0\le\ell\le L$, define the swap assignment
\begin{equation}
a^{S;k\leftarrow\ell}_j=\begin{cases}L,&j\in S,\\ \ell,&j=k,\\ 0,&\text{otherwise}.\end{cases}
\label{eq:swap-route}
\end{equation}
It runs $m_L$ on $S$, $m_\ell$ at $k$ (instead of $m_0$), and $m_0$ elsewhere. Define the
gain of the swap assignment over the corner $a^S$:
\begin{equation}
\Delta^{k\leftarrow\ell}(S)=G(a^{S;k\leftarrow\ell})-G(a^S).
\label{eq:swap-gain}
\end{equation}
In particular, $a^{S;k\leftarrow L}=a^{S\cup\{k\}}$, so
\begin{equation}
\Delta^{k\leftarrow L}(S)=G(a^{S;k\leftarrow L})-G(a^S)=G(a^{S\cup\{k\}})-G(a^S).
\label{eq:corner-gain}
\end{equation}

\begin{proposition}
\label{prop:hybrid}
For all $k\in\Nodes$, $S\subseteq\Nodes\setminus\{k\}$ and $0<\ell<L$, the
predictor $G_\theta$ satisfies
\begin{equation}
G_\theta(a^{S;k\leftarrow\ell})
=G(a^S)+{\sigma\bigl(\alpha_k+\beta_k^\top x_\ell+\textstyle\sum_{j\in S\cap\Parents(k)}\rho_{jk}\bigr)}\,\Delta^{k\leftarrow L}(S).
\label{eq:hybrid}
\end{equation}
\end{proposition}

It follows from \cref{prop:hybrid} that the swap gains
$\Delta^{k\leftarrow\ell}(S)$ satisfy:
\begin{equation}
\Delta^{k\leftarrow\ell}(S)={\sigma\bigl(\alpha_k+\beta_k^\top x_\ell+\textstyle\sum_{j\in S\cap\Parents(k)}\rho_{jk}\bigr)}\,\Delta^{k\leftarrow L}(S)
+\varepsilon_\theta(S;k,\ell),
\label{eq:hybrid-discrepancy}
\end{equation}
where $\varepsilon_\theta(S;k,\ell)
=G(a^{S;k\leftarrow\ell})-G_\theta(a^{S;k\leftarrow\ell})$
is the misspecification error. In words, switching node $k$ from $m_0$ to $m_\ell$
recovers a fraction of the gain of switching it to
$m_L$, up to this error. This fraction depends on node $k$, on the features of $m_\ell$ and on which parents of $k$ are in $S$. Both $\Delta^{k\leftarrow\ell}(S)$ and $\Delta^{k\leftarrow L}(S)$ can be
estimated from the scores of only three assignments: $a^S$,
$a^{S;k\leftarrow\ell}$ and $a^{S\cup\{k\}}$. This turns the latent model
\eqref{eq:mixture} into a regression problem. It gives a supervision signal for $\theta$ without
ever observing $B$.

With $M$ tasks, let $Z_j(a)$ be the score of assignment $a$ on task $j$.
We estimate both gains from the scores:
\begin{align}
\widehat\Delta^{k\leftarrow\ell}(S)&=\frac1M\sum_{j=1}^M
\bigl[Z_j(a^{S;k\leftarrow\ell})-Z_j(a^S)\bigr],\\
\widehat\Delta^{k\leftarrow L}(S)&=\frac1M\sum_{j=1}^M
\bigl[Z_j(a^{S\cup\{k\}})-Z_j(a^S)\bigr].
\end{align}
We fit $\theta$ by minimizing the squared error of
\eqref{eq:hybrid-discrepancy}. Write the residual as
\begin{equation}
e_\theta(S;k,\ell)=\widehat\Delta^{k\leftarrow\ell}(S)
-{\sigma\bigl(\alpha_k+\beta_k^\top x_\ell+\textstyle\sum_{j\in S\cap\Parents(k)}\rho_{jk}\bigr)}\,\widehat\Delta^{k\leftarrow L}(S).
\label{eq:fit-residual}
\end{equation}
A natural objective is the sum of the squared residuals:
\begin{equation}
\widehat{\FitLoss}_{\mathrm{unif}}(\theta)=\frac1{K(L-1)}\sum_{k\in\Nodes}\sum_{\ell=1}^{L-1}\sum_{S\subseteq\Nodes\setminus\{k\}}
e_\theta(S;k,\ell)^2.
\label{eq:unweighted-fit}
\end{equation}
However, evaluating it requires the swap assignments of all
$2^{K-1}$ sets $S$ for each node. 
To reduce this cost, we turn to Shapley weights \citep{shapley1953,castro2009polynomial}. In machine learning, Shapley values are mostly used for interpretability, where they attribute the prediction of a model to its input features \citep{lundberg2017unified}. We instead use the Shapley weights for estimation: they let us replace \eqref{eq:unweighted-fit} by a weighted objective that a few sampled permutations of the nodes can estimate.
For $k\in\Nodes$ and $S\subseteq\Nodes\setminus\{k\}$, define the Shapley weight of $S$ for node $k$ as
\begin{equation}
w_k(S)=\frac{|S|!\,(K-|S|-1)!}{K!}.
\label{eq:weights}
\end{equation}
We weight each squared residual by its Shapley weight and minimize instead
\begin{equation}
\widehat{\FitLoss}(\theta)=\frac1{K(L-1)}\sum_{k\in\Nodes}\sum_{\ell=1}^{L-1}\sum_{S\subseteq\Nodes\setminus\{k\}}
w_k(S)\,e_\theta(S;k,\ell)^2.
\label{eq:weighted-fit}
\end{equation}
We now describe how
this sampling works: the Shapley weights turn $\widehat{\FitLoss}$ into an average over random permutations of the nodes, which a few sampled permutations can estimate.

Define $\mathfrak S_K$ as the set of permutations of $\Nodes$. The
set of nodes before $k$ in a permutation $\pi\in\mathfrak S_K$ is
\begin{equation}
\pre_\pi(k)=\{j\in\Nodes:\pi^{-1}(j)<\pi^{-1}(k)\}.
\end{equation}
In the running example, $\pi=(2,1,3)$ gives $\pre_\pi(2)=\varnothing$,
$\pre_\pi(1)=\{2\}$ and $\pre_\pi(3)=\{1,2\}$. Let $\Pi$ be a permutation sampled uniformly at random from $\mathfrak S_K$. Then
\begin{equation}
\mathbb P\bigl(\pre_\Pi(k)=S\bigr)=w_k(S),
\label{eq:shapley-weights}
\end{equation}
so the objective \eqref{eq:weighted-fit} becomes
\begin{equation}
\widehat{\FitLoss}(\theta)=\frac1{K(L-1)}\sum_{k\in\Nodes}\sum_{\ell=1}^{L-1}
\E_\Pi\bigl[e_\theta(\pre_\Pi(k);k,\ell)^2\bigr].
\end{equation}
Sampling $n$ permutations $\Pi_1,\ldots,\Pi_n$ i.i.d.\ uniform on
$\mathfrak S_K$, independently of the scores $Z_j(a)$, gives the
estimator
\begin{equation}
\widehat\theta_n\in\argmin_{\theta\in\Theta}\
\sum_{k\in\Nodes}\sum_{\ell=1}^{L-1}\frac1n\sum_{i=1}^n
e_\theta\bigl(\pre_{\Pi_i}(k);k,\ell\bigr)^2,
\label{eq:sampled-fit}
\end{equation}
where the parameter space $\Theta$ is compact, which guarantees that a minimizer exists.
The swap assignments that need runs are no longer those of all $2^{K-1}$ sets
$S$ for each node, but only those of the sampled sets $S=\pre_{\Pi_i}(k)$.

\Cref{app:extensions} describes two extensions of this estimator. The first adds a ridge penalty that shrinks $\theta$ toward prior values. It helps when the scores carry little information about $\theta$, for example with few tasks or small gains $\Delta^{k\leftarrow L}(S)$. The second uses scores on the output of a single node, such as a syntax check, when the workflow provides them. Each such score adds residuals of the form \eqref{eq:fit-residual} for the same $\theta$. In our experiments, we use a small ridge penalty for numerical stability and no intermediate scores (\cref{app:fitting}).

\subsection{Assignment under a budget}
\label{sec:prediction}

The prediction $G_\theta(a)$ in \eqref{eq:mixture} uses the
gains $G(a^S)$ of all the corners, which are unknown. A natural approach
to estimate them is to use the scores on the $M$ tasks,
\begin{equation}
\widehat G(a^S)=\frac1M\sum_{j=1}^M\bigl[Z_j(a^S)-Z_j(a^\varnothing)\bigr],
\end{equation}
and then to extend these estimates to every assignment by forming the plug-in estimator of \eqref{eq:mixture}, with
$\widehat\theta_n$ and $\widehat G(a^{S_b})$ in place of $\theta$ and $G(a^{S_b})$:
\begin{equation}
\widehat G(a)=\sum_{b\in\{0,1\}^K}P_{\widehat\theta_n}(b\mid a)\,\widehat G(a^{S_b}).
\label{eq:full-prediction}
\end{equation}
We call this estimator \CornerFull{}. We also consider its variant \emph{with all sets}, which fits $\theta$ on every set $S$ instead of sampled permutations, by minimizing the objective \eqref{eq:weighted-fit}.
Estimating $\widehat G(a^S)$ at every corner, however, needs $2^K$ assignments
per task. To avoid this cost, \Corner{} summarizes the corner gains with Shapley values \citep{shapley1953,castro2009polynomial}. The Shapley value of node $k\in\Nodes$ is the weighted sum of
its gains of being upgraded from $m_0$ to $m_L$:
\begin{equation}
\phi_k=\sum_{S\subseteq\Nodes\setminus\{k\}}w_k(S)\,\Delta^{k\leftarrow L}(S).
\label{eq:shapley-value}
\end{equation}
Since $\mathbb P(\pre_\Pi(k)=S)=w_k(S)$ by \eqref{eq:shapley-weights}, the
Shapley value is an expectation over a random permutation,
$\phi_k=\E_\Pi[\Delta^{k\leftarrow L}(\pre_\Pi(k))]$. Viewing it this way lets us
estimate the Shapley value with the permutations used to fit $\theta$:
\begin{equation}
\widehat\phi_k=\frac1n\sum_{i=1}^n\widehat\Delta^{k\leftarrow L}\bigl(\pre_{\Pi_i}(k)\bigr).
\label{eq:shapley}
\end{equation}
We note that no further runs are required: all the assignments $a^S$ and
$a^{S\cup\{k\}}$ with $S=\pre_{\Pi_i}(k)$ already lie on the sampled
paths.

The Shapley values have a fundamental property. They decompose the
total gain across the individual nodes:
\begin{equation}
\sum_{k\in\Nodes}\phi_k=G(a^{\Nodes}).
\label{eq:efficiency}
\end{equation}
The same estimates $\widehat\phi_k$ also attribute the gain of the most capable assignment to the stages, at no additional cost. \Cref{prop:tasks} bounds their error.
Inspired by \eqref{eq:efficiency}, we use the first-order approximation of
$\widehat G(a^S)$
\[
\widehat G_1(a^S)=\sum_{k\in S}\widehat\phi_k.
\]
We bound the bias of this approximation in \cref{sec:higher-order}.
Extending it to every assignment as in \eqref{eq:full-prediction}, with
$\widehat G_1(a^{S_b})$ in place of $\widehat G(a^{S_b})$, gives the prediction
\begin{equation}
\widehat G_1(a)=\sum_{k\in\Nodes}\widehat\phi_k\,P_{\widehat\theta_n}(B_k=1\mid a).
\label{eq:additive-prediction}
\end{equation}
The derivation of \eqref{eq:additive-prediction} is deferred to
\cref{app:additive}. Under a budget $\Gamma$, \Corner{}'s chosen assignment is therefore
\begin{equation}
\widehat a_\Gamma\in\argmax_{\substack{a\in\{0,\ldots,L\}^K}}\widehat G_1(a)\quad \text{s.t.} \quad \Cost(a)\le\Gamma.
\label{eq:routing}
\end{equation}

\section{Complexity and guarantees}
\label{sec:analysis}

How many runs does \Corner{} need to fit its predictive model, and how close is its selected assignment to the best
assignment? \Cref{sec:complexity} counts the assignments it runs per task, and
\cref{sec:guarantees} bounds its prediction error and its regret.

\subsection{Complexity}
\label{sec:complexity}

We now count the number of assignments per task that each method runs.
\Cref{tab:complexity} compares \Corner{} with \CornerFull{}, which uses the estimated corner gains
$\widehat G(a^S)$ at all $2^K$ corners, versus exhaustive evaluation, which
runs every assignment.

\begin{table}[!h]
\centering
\caption{Corner gains, prediction and assignments per task for each method.}
\label{tab:complexity}
\small
\renewcommand{\arraystretch}{1.9}
\begin{tabular}{@{}lccc@{}}
\toprule
& \Corner{}, $\widehat G_1$ in \eqref{eq:additive-prediction} & \CornerFull{}, $\widehat G$ in \eqref{eq:full-prediction} & Exhaustive evaluation\\
\midrule
corner gains & $\widehat G_1(a^S)=\sum_{k\in S}\widehat\phi_k$ & $\widehat G(a^S)$ & none\\
prediction & $\sum_{k\in\Nodes}\widehat\phi_k\,P_{\widehat\theta_n}(B_k=1\mid a)$
& $\sum_{b\in\{0,1\}^K}P_{\widehat\theta_n}(b\mid a)\,\widehat G(a^{S_b})$
& $\frac1M\sum_{j=1}^M\bigl[Z_j(a)-Z_j(a^\varnothing)\bigr]$\\
assignments per task & $\boldsymbol{O\bigl(KL\log(KL)\bigr)}$ & $2^K+O\bigl(KL\log(KL)\bigr)$ & $\boldsymbol{(L+1)^K}$\\
\bottomrule
\end{tabular}
\end{table}

Both estimators \eqref{eq:full-prediction} and \eqref{eq:additive-prediction} first fit $\theta$. The objective \eqref{eq:sampled-fit}
needs, for each permutation $i\in[n]$ and each node $k\in\Nodes$, the assignments $a^S$, $a^{S\cup\{k\}}$ and
$a^{S;k\leftarrow\ell}$ for $0<\ell<L$, with $S=\pre_{\Pi_i}(k)$. For a
fixed $i$, these assignments form a path from $a^\varnothing$ to
$a^{\Nodes}$ that upgrades one node at a time in the order $\Pi_i$ (\cref{fig:overview}-\stepnum{1}). The
path goes through $K+1$ corners and, at each of its $K$ upgrades, through
$L-1$ swap assignments. All paths share $a^\varnothing$ and $a^{\Nodes}$, so
$n$ permutations need at most
\begin{equation}
2+n(K-1)+nK(L-1)=n(KL-1)+2
\label{eq:additive-count}
\end{equation}
assignments per task. If each node has a bounded number of parents,
$\max_{k\in\Nodes}|\Parents(k)|=O(1)$, then $n=O(\log(KL))$ permutations
suffice for $\widehat\theta_n$ to be near-optimal for the population
objective (\cref{prop:tasks}). Fitting $\theta$ therefore needs
$O(KL\log(KL))$ assignments per task. \CornerFull{} with all sets instead needs all $2^K$ corners and all
$K(L-1)2^{K-1}$ swap assignments. For $K=10$ and $L=4$, this is about
$16{,}000$ assignments per task, against about $40n$ with $n$ permutations and
about $10$ million for exhaustive evaluation.

\CornerFull{} estimates $\widehat G(a^S)$ at all $2^K$ corners, so it needs
$2^K+O(KL\log(KL))$ assignments per task. \Corner{} needs only the
$\widehat\phi_k$, whose assignments already lie on the sampled paths
(\cref{sec:prediction}). It therefore needs $O(KL\log(KL))$ assignments per
task.

\subsection{Theoretical guarantees}
\label{sec:guarantees}

\subsubsection{Concentration of the sampled averages}

The permutations are drawn independently of the scores. In
\cref{prop:permutations}, we therefore condition on the scores $Z_j(a)$
of the $M$ tasks.
For $k\in\Nodes$ and $0\le\ell\le L$, let
\[
\bar\Delta_{k\ell}^{(n)}=\frac1n\sum_{i=1}^n
\widehat\Delta^{k\leftarrow\ell}\bigl(\pre_{\Pi_i}(k)\bigr),\qquad
\mu_{k\ell}=\sum_{S\subseteq\Nodes\setminus\{k\}}w_k(S)\,
\widehat\Delta^{k\leftarrow\ell}(S).
\]

\begin{proposition}
\label{prop:permutations}
Let $\epsilon>0$ and $\delta\in(0,1)$. If
$n\ge2\epsilon^{-2}\log(2KL/\delta)$, then with probability at least
$1-\delta$ over $\Pi_1,\dots,\Pi_n$,
\[
\max_{k\in\Nodes,\,0\le\ell\le L}
\bigl|\bar\Delta_{k\ell}^{(n)}-\mu_{k\ell}\bigr|\le\epsilon.
\]
\end{proposition}

For $\ell=L$, $\bar\Delta_{kL}^{(n)}$ is the estimate $\widehat\phi_k$ of
\eqref{eq:shapley}. $\mu_{kL}$ is the Shapley weighted sum with the estimated gains
$\widehat\Delta^{k\leftarrow L}(S)$ instead of the true gains
$\Delta^{k\leftarrow L}(S)$. \Cref{prop:permutations} thus
bounds the error due to sampling permutations. The proof is in
\cref{app:hoeffding}.

\subsubsection{Uniform concentration of the fit}

On the $M$ tasks, define
\begin{align}
\widehat{\FitLoss}(\theta)&=\frac1{K(L-1)}\sum_{k\in\Nodes}\sum_{\ell=1}^{L-1}
\sum_{S\subseteq\Nodes\setminus\{k\}}w_k(S)\,e_\theta(S;k,\ell)^2,
\label{eq:all-sets-fit}\\
\widehat{\FitLoss}_n(\theta)&=\frac1{K(L-1)}\sum_{k\in\Nodes}\sum_{\ell=1}^{L-1}
\frac1n\sum_{i=1}^ne_\theta\bigl(\pre_{\Pi_i}(k);k,\ell\bigr)^2.
\label{eq:sampled-fit-normalized}
\end{align}

\begin{theorem}
\label{thm:uniform-fit}
Let $D=\max_{k\in\Nodes}|\Parents(k)|$, $\epsilon,\delta\in(0,1)$ and
$N_\epsilon=\lceil8/\epsilon\rceil$. If
\begin{equation}
n\ge\frac{2}{\epsilon^2}\Bigl[\log\frac{2K(L-1)}{\delta}
+2^D\log(N_\epsilon+1)\Bigr],
\label{eq:uniform-sample-size}
\end{equation}
then with probability at least $1-\delta$ over $\Pi_1,\dots,\Pi_n$,
\begin{equation}
\sup_\theta\bigl|
\widehat{\FitLoss}_n(\theta)-\widehat{\FitLoss}(\theta)\bigr|
\le\epsilon.
\label{eq:uniform-fit-bound}
\end{equation}
\end{theorem}

For a bounded $D$, the bound requires
$n=O(\log(KL))$ permutations, as \cref{prop:permutations} does. Since
$\widehat\theta_n$ minimizes $\widehat{\FitLoss}_n$, \cref{thm:uniform-fit}
gives, with probability at least $1-\delta$,
\begin{equation}
\widehat{\FitLoss}(\widehat\theta_n)
\le\inf_\theta\widehat{\FitLoss}(\theta)+2\epsilon.
\label{eq:empirical-oracle}
\end{equation}
Hence, $\widehat\theta_n$ is $2\epsilon$-optimal for the objective that
fits on all sets $S$ \eqref{eq:all-sets-fit}. \Cref{prop:tasks} adds the error due to the finite
number of tasks.

\subsubsection{Generalization to the task distribution}

\Cref{prop:permutations,thm:uniform-fit} condition on the scores of the
$M$ tasks. We now account for the finite number of tasks. Let
$\mathcal R=\{0,\ldots,L\}^K$ be the set of assignments and, for each task
$j\in[M]$, let $Z_j=\bigl(Z_j(a)\bigr)_{a\in\mathcal R}$ be the vector of
the scores of all assignments on task $j$. We assume that $Z_1,\dots,Z_M$ are
i.i.d.

Let $\FitLoss(\theta)$ be the population version of
\eqref{eq:all-sets-fit}, with the true gains instead of their estimates,
that is, with the misspecification error $\varepsilon_\theta(S;k,\ell)$ of
\eqref{eq:hybrid-discrepancy} instead of $e_\theta(S;k,\ell)$:
\[
\FitLoss(\theta)=\frac1{K(L-1)}\sum_{k\in\Nodes}\sum_{\ell=1}^{L-1}
\sum_{S\subseteq\Nodes\setminus\{k\}}w_k(S)\,\varepsilon_\theta(S;k,\ell)^2.
\]
Let $\mathcal A\subseteq\mathcal R$ be the set of corners and swap assignments.
It has $|\mathcal A|=2^K+K(L-1)2^{K-1}$ elements. For $\delta'\in(0,1)$, let
\[
b_M=\sqrt{\frac{\log(2|\mathcal A|/\delta')}{2M}}.
\]

\begin{proposition}
\label{prop:tasks}
Let $\epsilon,\delta,\delta'\in(0,1)$.
\begin{enumerate}[label=(\roman*),leftmargin=*]
\item If $n$ satisfies \eqref{eq:uniform-sample-size}, then with
probability at least $1-\delta-\delta'$,
\begin{equation}
\FitLoss(\widehat\theta_n)\le\inf_\theta\FitLoss(\theta)+2\epsilon+8b_M.
\label{eq:population-oracle}
\end{equation}
\item If $n\ge2\epsilon^{-2}\log(2KL/\delta)$, then with probability at
least $1-\delta-\delta'$,
\begin{equation}
\max_{k\in\Nodes}|\widehat\phi_k-\phi_k|\le\epsilon+2b_M.
\label{eq:population-shapley}
\end{equation}
\end{enumerate}
\end{proposition}

The proof is in \cref{app:task-error}.

\subsubsection{Bias of the first-order approximation}
\label{sec:higher-order}

In \Corner{}, we replace the gains $G(a^S)$ by their first-order
approximation $\sum_{k\in S}\phi_k$. For
$A\subseteq\Nodes$, the Harsanyi dividend \citep{Harsanyi1982} is
\[
d_A=\sum_{T\subseteq A}(-1)^{|A|-|T|}G(a^T).
\]
Then, for all $S\subseteq\Nodes$ and $k\in\Nodes$, $G(a^S)=\sum_{A\subseteq S}d_A$
and $\phi_k=\sum_{A\ni k}d_A/|A|$.
A dividend $d_A$ with $|A|\ge2$ is the part of the gain that the nodes
of $A$ produce only together. The first-order approximation is exact
when $d_A=0$ for all $|A|\ge2$. Using the population Shapley values $\phi_k$ of
\eqref{eq:shapley-value}, the
first-order version of the prediction $G_\theta(a)$ in \eqref{eq:mixture} is
\[
G_{1,\theta}(a)=\sum_{k\in\Nodes}\phi_k\,P_\theta(B_k=1\mid a).
\]

\begin{proposition}
\label{prop:additive-bias}
For every assignment $a$,
\begin{equation}
G_\theta(a)-G_{1,\theta}(a)
=-\sum_{|A|\ge2}d_A\,\E_{B\sim P_\theta(\cdot\mid a)}
\Bigl[\frac{|A\cap S_B|}{|A|}\,\Indicator_{0<|A\cap S_B|<|A|}\Bigr].
\label{eq:exact-additive-bias}
\end{equation}
Therefore,
\begin{equation}
|G_\theta(a)-G_{1,\theta}(a)|\le H
=\sum_{|A|\ge2}\frac{|A|-1}{|A|}|d_A|.
\label{eq:additive-bias-bound}
\end{equation}
\end{proposition}

The bound $H$ holds uniformly over all assignments $a$ and parameters
$\theta$.

\subsubsection{Prediction error and regret}

We now combine
these results into a bound on the prediction error over all assignments
$a\in\mathcal R$, including the assignments with several intermediate models. For a parameter $\theta^\star$, let
\begin{equation}
\bar\varepsilon=\max_{a\in\mathcal R}\bigl|G(a)-G_{\theta^\star}(a)\bigr|
\label{eq:model-error}
\end{equation}
be its misspecification error over all assignments. For a node $k$ and a set $S\subseteq\Nodes\setminus\{k\}$, define $c_k(S)\in\{0,1\}^{\Parents(k)}$ as the state of the parents of $k$ under the corner $a^S$: its entry for a parent $j$ is $1$ if $j\in S$, and $0$ otherwise. For $k\in\Nodes$ and $c\in\{0,1\}^{\Parents(k)}$, let
\begin{equation}
W_k(c)=\sum_{\substack{S\subseteq\Nodes\setminus\{k\}\\ c_k(S)=c}}w_k(S)\,\Delta^{k\leftarrow L}(S)^2,
\qquad\kappa=\min_{\substack{k\in\Nodes\\ c\in\{0,1\}^{\Parents(k)}}}W_k(c).
\label{eq:excitation}
\end{equation}
If $W_k(c)=0$, then $\Delta^{k\leftarrow L}(S)=0$ for every $S$ with $c_k(S)=c$, so
these sets give no direct information about
$P_\theta(B_k=1\mid B_{\Parents(k)}=c,\,a_k=\ell)$. The condition $\kappa>0$ excludes this case.

\begin{theorem}
\label{thm:prediction}
Suppose $\kappa>0$. Let $V=\max_{S\subseteq\Nodes}G(a^S)-\min_{S\subseteq\Nodes}G(a^S)$ and
\[
F=V\min\Bigl\{1,\sqrt{\tfrac{2K^2(L-1)}{\kappa}
\bigl[\FitLoss(\widehat\theta_n)+\FitLoss(\theta^\star)\bigr]}\Bigr\}.
\]
Then,
\begin{align}
\max_{a\in\mathcal R}|\widehat G(a)-G(a)|&\le\bar\varepsilon
+\max_{S\subseteq\Nodes}|\widehat G(a^S)-G(a^S)|+F,
\label{eq:full-error}\\
\max_{a\in\mathcal R}|\widehat G_1(a)-G(a)|&\le\bar\varepsilon
+\sum_{k\in\Nodes}|\widehat\phi_k-\phi_k|+H+F.
\label{eq:additive-error}
\end{align}
\end{theorem}

The bounds hold for every $\theta^\star$. Each is a sum of the misspecification
error $\bar\varepsilon$, the error on the corner gains, the error $H$
of \cref{prop:additive-bias} for \Corner{}, and the error $F$ on the
probabilities in \eqref{eq:conditional}. The term $F$ is small when $\FitLoss(\widehat\theta_n)$ and
$\FitLoss(\theta^\star)$ are small, that is when the latent model
fits the swap gains. By \cref{prop:tasks}, $\FitLoss(\widehat\theta_n)\le\inf_\theta\FitLoss(\theta)+2\epsilon+8b_M$ and
$\sum_{k\in\Nodes}|\widehat\phi_k-\phi_k|\le K(\epsilon+2b_M)$ hold simultaneously with
probability at least $1-2\delta-\delta'$.

\begin{corollary}
\label{cor:regret}
Let $\widehat a_\Gamma$ be the assignment \eqref{eq:routing}. Then
\[
G(a_\Gamma^\star)-G(\widehat a_\Gamma)\le2\Bigl(\bar\varepsilon
+\sum_{k\in\Nodes}|\widehat\phi_k-\phi_k|+H+F\Bigr).
\]
\end{corollary}

The same holds for $\widehat G$ with the right side of
\eqref{eq:full-error}. The proofs are in \cref{app:proofs}.

\section{Experiments}
\label{sec:experiments}

Does sharing information across assignments pay off on real workflows, and how
does the gain change with the size of the workflow? \Cref{sec:results} compares
\Corner{} with exhaustive evaluation on three benchmarks and seven model
ladders, and \cref{sec:synthetic} on synthetic workflows with up to $20$ nodes.

\subsection{Benchmarks and model ladders}

\begin{figure}[t]
\centering
\definecolor{sweteal}{HTML}{0F8B8D}\definecolor{birdgreen}{HTML}{3A7D44}
\resizebox{\linewidth}{!}{
\begin{tikzpicture}[x=1mm, y=1mm,
  wnode/.style={rounded corners=2pt, draw=#1, line width=0.8pt, fill=#1!8, minimum width=15mm, minimum height=6mm, font=\small, inner sep=1.5pt},
  wedge/.style={-{Stealth[length=1.6mm]}, line width=0.8pt, black!45},
  wtitle/.style={font=\small\bfseries, anchor=south},
  wbox/.style={rounded corners=4pt, draw=black!15, line width=0.6pt, fill=black!2}]
\foreach \x in {0,68,136} \draw[wbox] (\x-11,-16) rectangle (\x+55,22);
\node[wtitle] at (22,14) {(a) TAT-QA, $K=3$};
\node[wnode=tableblue] (a1) at (6,7) {\textcolor{tableblue}{\faTable}\ \textbf{Table}};
\node[wnode=textpurple] (a2) at (6,-6) {\textcolor{textpurple}{\faAlignLeft}\ \textbf{Text}};
\node[wnode=answerorange] (a3) at (38,0.5) {\textcolor{answerorange}{\faCalculator}\ \textbf{Compute}};
\draw[wedge] (a1.east) -- (a3.west); \draw[wedge] (a2.east) -- (a3.west);
\begin{scope}[shift={(68,0)}]
\node[wtitle] at (22,14) {(b) SWE-bench Verified, $K=3$};
\node[wnode=sweteal] (b1) at (0,0.5) {\textcolor{sweteal}{\faFile}\ \textbf{File}};
\node[wnode=sweteal] (b2) at (22,0.5) {\textcolor{sweteal}{\faListOl}\ \textbf{Lines}};
\node[wnode=sweteal] (b3) at (44,0.5) {\textcolor{sweteal}{\faCode}\ \textbf{Patch}};
\draw[wedge] (b1.east) -- (b2.west); \draw[wedge] (b2.east) -- (b3.west);
\end{scope}
\begin{scope}[shift={(136,0)}]
\node[wtitle] at (22,14) {(c) BIRD-SQL, $K=4$};
\node[wnode=birdgreen] (c1) at (1,0.5) {\textcolor{birdgreen}{\faSearch}\ \textbf{Analyze}};
\node[wnode=birdgreen] (c2) at (23,7) {\textcolor{birdgreen}{\faSitemap}\ \textbf{Schema}};
\node[wnode=birdgreen] (c3) at (23,-6) {\textcolor{birdgreen}{\faDatabase}\ \textbf{Values}};
\node[wnode=birdgreen] (c4) at (45,0.5) {\textcolor{birdgreen}{\faTerminal}\ \textbf{SQL}};
\draw[wedge] (c1.east) -- (c2.west); \draw[wedge] (c1.east) -- (c3.west);
\draw[wedge] (c2.east) -- (c4.west); \draw[wedge] (c3.east) -- (c4.west);
\draw[wedge] (c1.south) to[out=-70, in=-110, looseness=0.8] (c4.south);
\end{scope}
\end{tikzpicture}}
\caption{Workflows of three benchmarks. (a) TAT-QA answers a question on a
financial report: \nd{Table} and \nd{Text} extract values, and \nd{Compute}
combines them. (b) SWE-bench fixes a GitHub issue: \nd{File} and \nd{Lines}
localize the edit, and \nd{Patch} writes it. (c) BIRD-SQL answers a question on
a database: \nd{Analyze} parses it, \nd{Schema} and \nd{Values} find the
relevant tables, columns and values, and \nd{SQL} writes the query.}
\label{fig:workflows}
\end{figure}
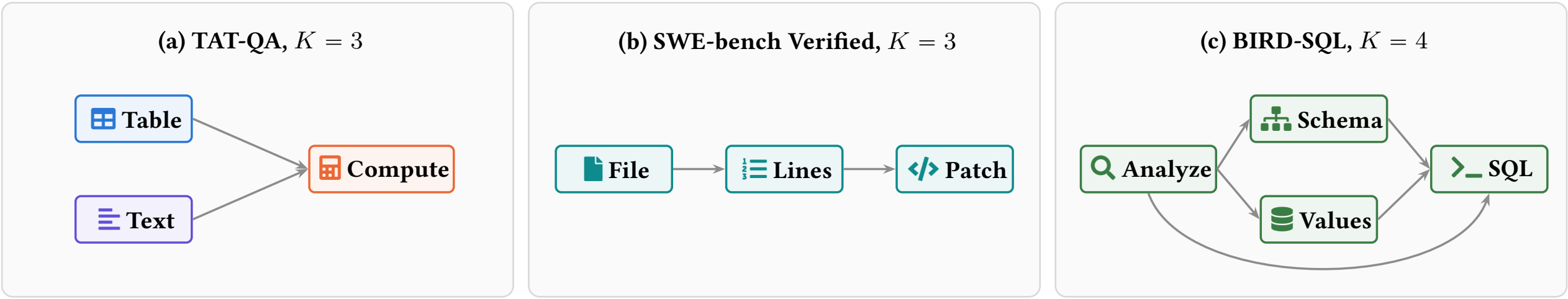

We evaluate \Corner{} on three benchmarks, whose workflows are shown in
\cref{fig:workflows}. TAT-QA \citep{zhu2021tatqa} contains
questions on financial reports, each with a table and a text, of which we use the
$1{,}663$ of the released test set. Its
workflow has $K=3$ nodes: \nd{Table} and \nd{Text} extract the relevant values,
and \nd{Compute} combines them into the answer. Answers are scored by exact
match: $Z=1$ if both the answer and its scale match the gold answer, and
$Z=0$ otherwise. SWE-bench Verified
\citep{jimenez2024swebench,openai2024verified} contains GitHub issues,
of which we use the $280$ whose gold patch changes a single block of consecutive lines, called a hunk, in one file. Its workflow is a chain of
$K=3$ nodes: \nd{File} localizes the file to edit, \nd{Lines} localizes the lines, and \nd{Patch}
writes the patch. Each node is a ReAct agent \citep{yao2022} that
reads, searches and lists files before submitting its answer. Patches are
scored by resolution: $Z=1$ if the repository's tests pass after the
patch is applied, and $Z=0$ otherwise. BIRD-SQL
\citep{li2023bird} contains questions on databases, of which we use the $1{,}534$ of
the development set. Its
workflow has $K=4$ nodes: \nd{Analyze} parses the question, \nd{Schema} and
\nd{Values} find the relevant tables, columns and values, and \nd{SQL} writes the
query from the outputs of all three. Queries are scored by execution
accuracy: $Z=1$ if the query returns the gold rows, and $Z=0$ otherwise. All three scores are verifiable.

The seven ladders vary model size, reasoning effort, specialization,
and family (\cref{tab:ladders}).
The models come from six families: Qwen3.5 and Qwen3-Coder
\citep{qwen35,yang2025qwen3}, Gemma 3 \citep{gemma3}, Kimi K2.6
\citep{kimik2}, gpt-oss \citep{gptoss}, Ministral \citep{ministral} and
Llama 3.1 \citep{llama3}.

\begin{table}[t]
\centering
\caption{Model ladders.}
\label{tab:ladders}
\small
\begin{tabularx}{\linewidth}{@{}lXrrr@{}}
\toprule
Task & Model ladder & $L+1$ & $K$ & $(L+1)^K$\\
\midrule
TAT-QA & Qwen3.5 0.8B $\to$ 2B $\to$ 4B $\to$ 9B $\to$ 27B & 5 & 3 & 125\\
TAT-QA & Gemma 3 4B $\to$ 12B $\to$ 27B & 3 & 3 & 27\\
TAT-QA & Qwen3.5 9B $\to$ 27B $\to$ Kimi K2.6 & 3 & 3 & 27\\
TAT-QA & gpt-oss-20b low $\to$ medium $\to$ high effort & 3 & 3 & 27\\
TAT-QA & Ministral-8B $\to$ Llama-3.1-8B $\to$ Qwen3.5-9B & 3 & 3 & 27\\
SWE-bench & Qwen3.5 4B $\to$ 9B $\to$ Qwen3-Coder-30B-A3B
$\to$ Qwen3.5 27B & 4 & 3 & 64\\
BIRD-SQL & Qwen3.5 4B $\to$ 9B $\to$ 27B & 3 & 4 & 81\\
\bottomrule
\end{tabularx}
\end{table}

\subsection{Evaluation protocol}
\label{sec:protocol}

We fit every method on the same $M$ tasks and plot each metric against the
compute $C$, which is the number of runs (\cref{sec:setup}). A method that
runs $r$ assignments per task on $M$ tasks has compute $C=Mr$
(\cref{tab:complexity}). We compare \Corner{}, which predicts with the first-order approximation
$\widehat G_1$ in \eqref{eq:additive-prediction}, and \CornerFull{}, which predicts with $\widehat G$ in \eqref{eq:full-prediction}, both fitted from $n\in\{1,3\}$
permutations, \CornerFull{} with all sets, and exhaustive
evaluation, which runs every assignment on the same $M$ tasks and estimates $G(a)$ by
the difference between the mean scores of $a$ and $a^\varnothing$ on these tasks. Exhaustive evaluation is the baseline. The other methods are variants of our approach: \CornerFull{} and \Corner{} share the latent model and differ only in the corner gains. \CornerFull{} runs all $2^K$ corners, while \Corner{} approximates them with Shapley values, at a much lower cost. \Corner{} and \CornerFull{} use one-hot encoded features $x_\ell$ that simply indicate the
intermediate model (\cref{app:features} compares other features).

For each benchmark, we split the tasks at random into two halves: train and test. Every
method is fitted on the first $M$ tasks of the training set, for $M$ on a grid
from $10$ tasks up to the whole training set size (\cref{app:grid}). We estimate the true gain
$G(a)$ of every assignment from the test set, and use this estimate in place of $G(a)$ in the metrics below. We average the
metrics over $200$ random splits. Each point in
\cref{fig:results-main,fig:results-ladders} is one value of $M$, placed at its
compute $C=Mr$.

Let $\widehat g(a)$ be the predicted gain of assignment $a$ for a given
method. We report two metrics, one for the prediction and one for the selected assignment. The Spearman rank correlation over all assignments,
\begin{equation}
\rho=\Corr\!\left(\rank(\widehat g),\rank(G)\right),
\label{eq:rank-correlation}
\end{equation}
measures how well $\widehat g$ orders the assignments. It does not depend on
the cost model or the budget, so it informs how well a single fit would serve
any of them (\cref{app:rho-regret}). The normalized regret
\begin{equation}
\frac{G(a^\star_\Gamma)-G(\widehat a_\Gamma)}{G(a^{\Nodes})},
\label{eq:experimental-regret}
\end{equation}
where $a^\star_\Gamma$ and $\widehat a_\Gamma$ maximize $G$ and $\widehat g$,
respectively, over the assignments with $\Cost(a)\le\Gamma$, measures the
quality of the selected assignment: the gain lost by choosing $\widehat a_\Gamma$ instead of the best
assignment within the budget $\Gamma$. We average it over four
budgets\footnote{The cost of an assignment is a proxy for floating-point
operations (\cref{app:cost}).} between the cheapest and the most expensive
assignment.

\subsection{Results}
\label{sec:results}

\begin{figure}[t]
\centering
\includegraphics[width=\linewidth]{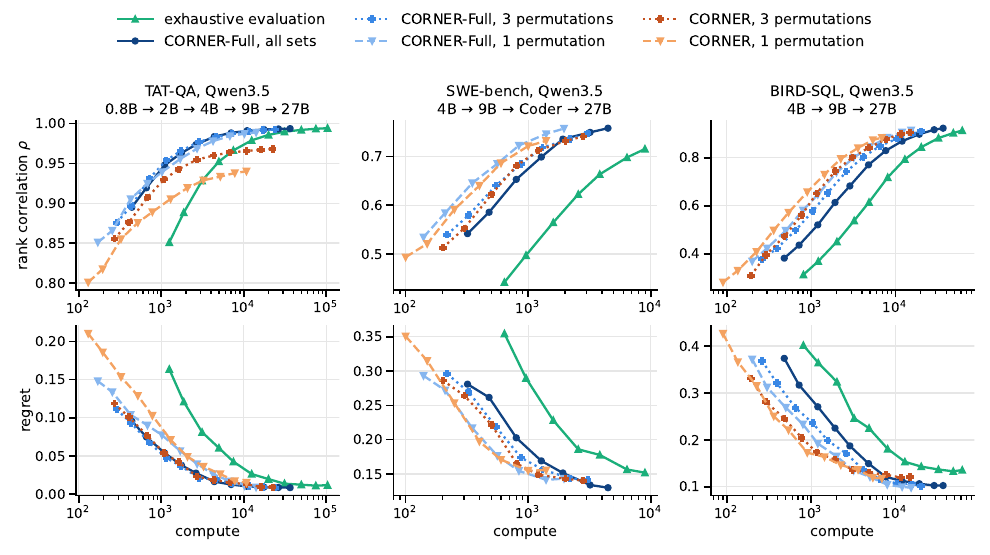}
\caption{\textbf{On the three benchmarks, \Corner{} reaches the regret of
exhaustive evaluation with fewer runs.} Rank correlation $\rho$ (top, higher is better) and regret
(bottom, lower is better) against compute
on TAT-QA with the Qwen3.5 size ladder, SWE-bench and BIRD-SQL. Each
point is the mean over $200$ random splits.}
\label{fig:results-main}
\end{figure}

\begin{figure}[t]
\centering
\includegraphics[width=\linewidth]{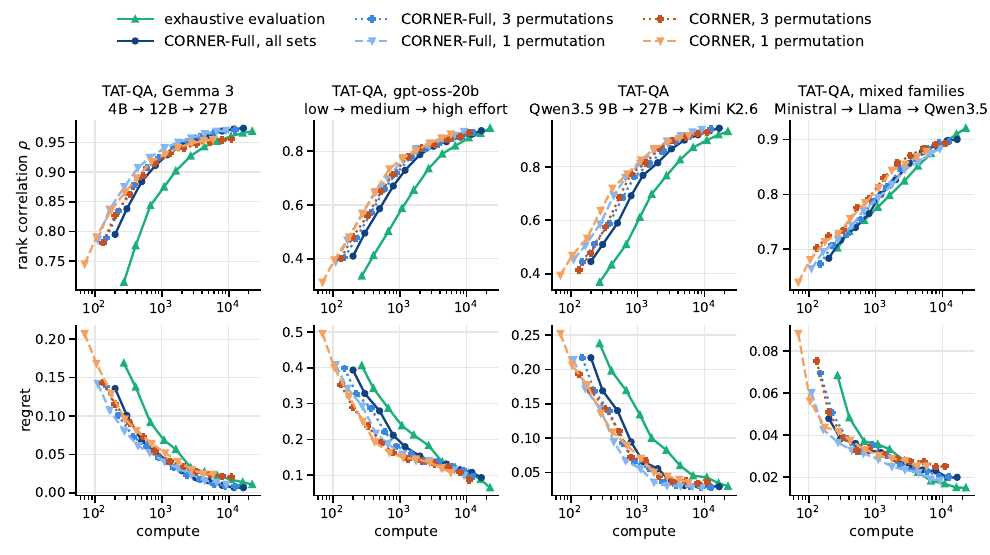}
\caption{\textbf{On four other ladders, \Corner{} has a lower regret than exhaustive evaluation at low compute.} Rank
correlation $\rho$ (top, higher is better) and regret
(bottom, lower is better) against compute
on TAT-QA with four other ladders: Gemma 3 sizes, gpt-oss-20b reasoning
effort, Qwen3.5 with Kimi K2.6 as the most capable model, and mixed
families. Each point is the mean over $200$ random splits.}
\label{fig:results-ladders}
\end{figure}

\Cref{fig:results-main,fig:results-ladders} compare the methods at equal
compute, and \cref{tab:methods} in \cref{app:method-table} gives their values
at four compute values. We group the ladders by what changes along the ladder.

\paragraph{Why does \Corner{} need fewer runs?} Exhaustive evaluation estimates
each assignment from only its own runs. \Corner{} instead fits one fraction for
each node, model and state of the parents, and each fraction is shared by many
assignments. Every run of a swap assignment therefore informs the prediction of
all the assignments that use the same model at the same node. Our experimental results demonstrate this intuition: at low compute, \Corner{} has a lower regret than exhaustive evaluation on all seven ladders.

\paragraph{Model size.} On the four size ladders, TAT-QA with Qwen3.5 and
Gemma 3, SWE-bench and BIRD-SQL, both \Corner{} and \CornerFull{} rank the
assignments better and have lower regret than exhaustive evaluation at low
compute. On the two TAT-QA ladders, exhaustive evaluation catches up only at
the largest compute, when it can afford many tasks for every assignment. On
SWE-bench and BIRD-SQL, exhaustive evaluation lags behind \Corner{} and \CornerFull{} over the whole compute range. The
variants fitted from permutations run the fewest assignments per task, so at equal compute they are fitted on more tasks, and
are the best at low compute on SWE-bench and BIRD-SQL. On BIRD-SQL,
\Corner{} with one permutation has the highest $\rho$ and the lowest regret
at low compute, and \CornerFull{} has the lowest regret at large
compute, since it measures the corner gains that \Corner{} approximates to first order. On TAT-QA with five Qwen3.5 models, \Corner{} ranks the assignments
less well than \CornerFull{}, but its regret is close to that of
\CornerFull{} except at the smallest compute.\footnote{On this
ladder, \cref{app:features} replaces the one-hot features of the five Qwen3.5
models by their MMLU-Pro scores or log active parameters. MMLU-Pro improves the rank correlation at every compute and lowers the regret at most of them. Log active parameters lower the regret at
low compute, but rank the assignments less well and have a higher regret at
larger compute.} The rank correlation measures errors on all assignments, while regret only depends on the assignments selected within each budget. With Gemma 3, the
regret of \Corner{} stays above that of \CornerFull{} and
exhaustive evaluation at large compute. This ladder has only $27$ assignments, so exhaustive evaluation can run each of them on many tasks, and the bias of the first-order approximation becomes the main source of error.

\paragraph{Reasoning effort.} When the ladder varies the reasoning effort
of gpt-oss-20b, \Corner{} and \CornerFull{} are ahead of exhaustive
evaluation at low compute. The gap closes as compute grows, and at its largest compute, beyond that of the other methods, exhaustive evaluation is ahead in both metrics. This ladder also has only $27$ assignments, so exhaustive evaluation can run each of them on many tasks. \CornerFull{} is behind as well, so the bias of the first-order approximation is not the cause.

\paragraph{A stronger most capable model.} With Kimi K2.6 as $m_L$,
\Corner{} and \CornerFull{} are ahead of exhaustive evaluation over most
of the compute range, in both metrics. \Corner{} stays close to \CornerFull{}, so the bias of the first-order approximation is small on this ladder, and sharing runs across assignments helps until exhaustive evaluation can run each assignment on many tasks at large compute.

\paragraph{Mixed families.} With Ministral-8B, Llama-3.1-8B and
Qwen3.5-9B, no method has a consistent advantage. All methods have
similar $\rho$. Exhaustive evaluation has the highest regret at low compute
and the lowest at large compute. These three models have similar sizes and cost about the same, so this is not a
practical assignment scenario.

\subsection{Synthetic workflows}
\label{sec:synthetic}

How does the gain change as workflows grow to many more nodes? The real
workflows have three or four nodes, so we simulate workflows with
$K\in\{3,6,10,15,20\}$ nodes and
$L+1\in\{3,5,9\}$ models. The DAG is a chain, or a chain with one extra edge
into each node from an earlier node. We use two kinds of data generating processes to create the simulated data. In the first,
the scores follow the latent model of \cref{sec:method}. In the second, each
node succeeds with a probability that grows with the capability of its model
and drops with the number of failed parents, so the latent model is not
exact. Define a regime as a pair of a data generating process and a DAG structure. For each
regime and each pair $(K,L)$, we draw $50$ random datasets (\cref{app:synthetic}).

For each dataset, we draw a training set of $1{,}000$ tasks and, independently, a test set of $20{,}000$ tasks. Every method is fitted on the first $M$ tasks of the training set, for $M$ from $10$ to
$1{,}000$, and we plot each metric against the compute $C=Mr$. We estimate the true gain
$G(a)$ of every assignment by the difference between the mean scores of $a$ and $a^\varnothing$ on the test set, and use this estimate in place of $G(a)$ in the metrics. When $(L+1)^K>2{,}000$, we compute the metrics on a sample of the assignments: the $L+1$ assignments that run one model at every node and $2{,}000$ assignments drawn uniformly at random (\cref{app:synthetic}). All methods are evaluated on the same sample and choose among the same assignments. \Corner{} runs the assignments along its paths, whether or not they are in the sample. Exhaustive evaluation runs all $(L+1)^K$ assignments, so its compute is $M(L+1)^K$, and the metrics only use its estimates on the sample. Since exhaustive evaluation estimates each gain from the runs of that assignment alone, these estimates do not depend on the other assignments. Simulating only the sampled assignments therefore gives the same metric values. \CornerFull{} has no such shortcut: its prediction of every assignment, including those in the sample, is a mixture over the gains of all $2^K$ corners, so we must simulate all of them. We therefore run it only up to $K=10$. The number of permutations that our analysis requires grows like $\log(KL)$ (\cref{sec:analysis}). Since the synthetic workflows reach $K=20$ and $L=8$, we also run \Corner{} with $n=10$ permutations. Summing over all $2^K$ states $b$, as in \eqref{eq:full-prediction}, becomes too costly as $K$ grows. For \Corner{} and \CornerFull{}, we therefore estimate $P_{\widehat\theta_n}(B\mid a)$ from $16{,}384$ draws of $B$ along the DAG (\cref{app:synthetic}).

\begin{figure}[p]
\centering
\includegraphics[width=\linewidth]{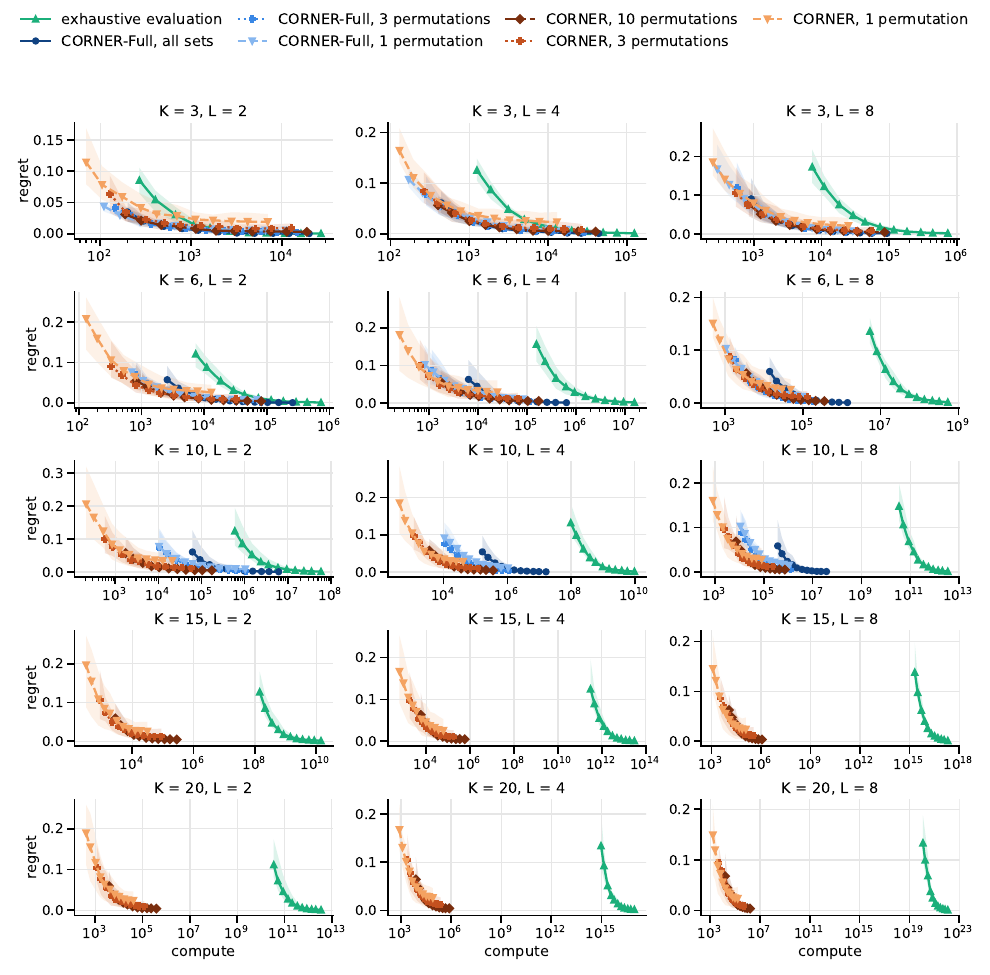}
\caption{\textbf{The compute exhaustive evaluation needs grows like
$(L+1)^K$, while that of \Corner{} stays small.} Regret (lower is better)
against compute on synthetic workflows with
$K$ nodes (rows) and $L+1$ models (columns). Each line is the mean over the
four regimes of the mean over $50$ datasets. The band goes from the lowest to the
highest regime.}
\label{fig:synth-regret}
\end{figure}

\Cref{fig:synth-regret} shows the regret. The rank correlation $\rho$, which follows the same pattern, is in \cref{fig:synth-rho} in
\cref{app:synthetic}. The compute that exhaustive evaluation
needs grows like $(L+1)^K$. \Corner{} with three or ten permutations reaches a
low regret at a compute that grows much more slowly with $K$ and $L$, so the
gap between the two reaches many orders of magnitude. With one permutation,
\Corner{} keeps a higher regret, since it estimates each Shapley value from a single order of the nodes. Up to six nodes, \CornerFull{}
fitted from permutations is close to \Corner{}. With ten nodes, it needs more
compute for the same regret, since it also runs all $2^K$ corners.

{\let\FloatBarrier\relax\section{Related work}
\label{sec:related}

\paragraph{Query-level routing.}
Many LLM routers select models for individual queries.
FrugalGPT \citep{chen2023frugalgpt} queries a sequence of increasingly expensive models and stops when an answer's predicted reliability 
score exceeds a threshold. Hybrid LLM \citep{ding2024hybrid} trains a router that
sends a query to a small or a large model based on predicted difficulty and a target quality level, 
while RouteLLM \citep{ong2025routellm} learns the same two-model choice from
human preference data. AutoMix \citep{aggarwal2024automix} starts with a small model and 
escalates to a larger one, based on the estimated correctness 
of the smaller model's output. RouterBench \citep{hu2024routerbench} 
evaluates query-level routers offline using precomputed model outputs. 
All these methods make routing decisions at the query level. \Corner{} focuses on the assignment of models across
workflow stages, where the value of a model at one stage depends on the models assigned to
other stages. A query-level router has no mechanism to account for these dependencies.

\paragraph{Model choice in agentic workflows.}
Several methods choose a model for each stage of an agentic workflow.
Unlike \Corner{}, most of them adapt the assignment to each query, or rely on
supervision beyond the final score.
LLMSelector \citep{chen2025optimizing} assigns one model to each module of a
fixed compound system, a DAG of LLM calls. It updates one module at a
time using an LLM diagnoser to identify errors
from the intermediate outputs and the desired answer, and maximizes
performance without a cost budget.
Topaz \citep{okamoto2026explainable} assigns models to subtasks from benchmark-based skill profiles,
without requiring measured workflow outcomes, and its objective is additive
across subtasks.
Aragog \citep{dai2025aragog} adapts the assignment of models to each input at runtime.
Its routers are trained on labels obtained by running every configuration offline.
AgentRouter \citep{paul2026agentrouter} trains a
classifier to select model tiers sequentially using per-step quality labels, and ProgRouter \citep{li2026progrouter}
selects a model at each step
by balancing predicted progress gains against
time and cost constraints. MasRouter \citep{yue2025masrouter}
and AgentBalance \citep{cai2025agentbalance} learn to configure
multi-agent systems for each query by determining which
agents participate, how they communicate, and which model
each agent uses.
In contrast, \Corner{} learns a static assignment from final scores
alone. It runs $O(KL\log(KL))$ assignments per task under a fixed workflow and
predicts the quality of all $(L+1)^K$ assignments.

\paragraph{Optimizing agentic systems.}
Other methods optimize the programs that define agentic workflows. 
DSPy \citep{khattab2023} optimizes the prompts and demonstrations of each module of a pipeline of 
LLM calls. 
ADAS \citep{hu2025adas} performs offline, domain-level search over agent programs, 
using a language model to write new agent designs in code
and validation performance to guide subsequent designs. 
Archon \citep{saadfalcon2025archon} uses Bayesian optimization to search over
model choices and inference-time techniques, such as sampling, ranking, and fusion,
balancing validation performance against compute cost.
These methods use end-to-end performance to guide optimization of
prompts, programs, or inference architectures. \Corner{} addresses a
complementary problem: given a fixed workflow, it predicts the quality of every assignment
from the evaluations of a few selected assignments.

\paragraph{Attribution and Shapley values.}
Shapley values \citep{shapley1953} divide the total gain of a cooperative game among its players, the multilinear extension \citep{owen1972} extends a game from the vertices $\{0,1\}^K$ to
the cube $[0,1]^K$, and averaging over sampled orders of the
players estimates the Shapley value \citep{castro2009polynomial}. In
multi-agent systems, HiveMind \citep{xia2026hivemind} computes the Shapley value of each agent,
prunes coalitions and reuses upstream outputs. The resulting attributions guide 
prompt updates of the weakest agent. 
Agent attribution can also be formulated as a cooperative game whose 
coalition values depend on the intervention protocol, such as
agent removal, agent replacement or prompt optimization \citep{lu2026agents}.
These works attribute performance to individual components. \Corner{} instead
uses Shapley values to predict performance, in two ways: following the Shapley
weights, it fits its model from a few random permutations instead of all sets
of stages, and it approximates the gain of each corner by the sum of the
estimated Shapley values of the stages it switches. Both reduce the number of
assignments \Corner{} needs to run.

\paragraph{Best-arm identification.}
Viewing assignments as independent arms leads to a best-arm identification problem \citep{kaufmann2016},
which requires sampling all $(L+1)^K$ arms in the absence of
additional structure. Best-arm identification returns the arm with the highest
mean, either within a fixed number of runs \citep{audibert2010best} or with a
fixed confidence \citep{kaufmann2016}. Elimination methods such as sequential
halving drop weak arms as runs accumulate \citep{karnin2013almost}, and the same
idea is used to select hyperparameters \citep{jamieson2016non}. Structured
variants share information across arms. In linear bandits \citep{soare2014best}, the mean of an arm
is linear in known features, and in combinatorial pure
exploration \citep{chen2014combinatorial}, the value of a set of base arms is the sum of their means. 
\Corner{} also shares information across arms,
but through a latent model on the workflow's DAG, in which the model at one
stage changes the value of the models at the stages it feeds. A linear model with
one feature per stage and model is additive across stages and misses this.
\Corner{} differs in two other ways. It chooses its runs in advance rather than
adaptively, and it predicts the quality of every assignment, so a single fit
serves any budget instead of returning one best arm.

}
\section{Discussion and limitations}
\label{sec:discussion}

\Corner{} trades having to introduce a model of the unmeasured assignments for sharing information across assignments \citep{james1961,efron2010}: at equal compute, it estimates the quality of each measured assignment from more tasks. On
the size ladders, the reasoning-effort ladder and the ladder with a
frontier model as $m_L$, \Corner{} reaches the regret of
exhaustive evaluation with far fewer runs at low and medium compute. On
SWE-bench and BIRD-SQL, it stays ahead of exhaustive evaluation over the whole compute range. On the
TAT-QA ladders, exhaustive evaluation catches up at the largest compute. On the mixed-family ladder, no method has a consistent advantage. On synthetic
workflows with up to $20$ nodes, the compute that \Corner{} needs grows much
more slowly with $K$ than that of exhaustive evaluation or \CornerFull{}. In practice, we recommend
\Corner{}: it runs the fewest assignments per task and scales to large
workflows (\cref{sec:synthetic}). \CornerFull{}
can rank the assignments better when compute is large enough to measure all
$2^K$ corners, and is a reasonable version of \Corner{} to run when this is computationally feasible.

\paragraph{Limitations.}
\begin{itemize}[leftmargin=*,itemsep=1pt]
\item \textbf{Misspecification.} The prediction is a mixture of corners with
one binary state per node. An intermediate model that is better than
$m_L$ or worse than $m_0$, or whose effect on downstream
nodes is not captured by one bit of information, results in an irreducible misspecification error $\bar\varepsilon$ (\cref{thm:prediction}).
\item \textbf{Scale.} The real workflows have three or four nodes. The
synthetic workflows go up to $20$ nodes, to study how the methods behave as
workflows grow (\cref{sec:synthetic}). There, we estimate $P_{\widehat\theta_n}(B_k=1\mid a)$
from draws of $B$, and we solve the assignment problem \eqref{eq:routing} over
a random sample of the assignments, since it is combinatorial in $K$. Validation on large, real-world workflows is needed.
\item \textbf{Scores.} Our benchmarks use verifiable scores. With an LLM judge or
a learned reward model, the quality $Q(a)$ that \Corner{} estimates would inherit
their errors. We do not test this case in this paper.
\end{itemize}

\section{Conclusion}

We asked how to find the best assignment of models to the stages of an agentic
workflow within a cost budget, without running every assignment. \Corner{}
answers this by learning from the experience of other assignments. It models the
gain of an intermediate model as a learned fraction of the gain of the most
capable one, fits these fractions from the assignments along a few
permutations, and predicts the quality of every assignment. It runs
$O(KL\log(KL))$ assignments per task instead of $(L+1)^K$, and reaches the
regret of exhaustive evaluation with several times fewer runs on real
workflows, and many orders of magnitude fewer on large synthetic ones.

Three directions remain open. First, \Corner{} chooses its runs in advance.
Choosing the next permutations from the runs so far could spend runs where the ranking is still uncertain. Second,
the feature study (\cref{app:features}) shows that describing each model by a
benchmark score works as well as giving each model its own parameter. A new
model could then enter a fit through its score, without starting from scratch.
Third, each node's latent state has only two values. A state with more values could capture more
of how intermediate models behave and reduce the misspecification error.

\bibliographystyle{abbrvnat}
\bibliography{references}

\clearpage
\tableofcontents
\clearpage

\appendix
\crefalias{section}{appendix}
\crefalias{subsection}{appendix}
\section{Extensions}
\label{app:extensions}

\subsection{Regularizer}
\label{app:regularizer}

The parameter $\theta$ can be weakly identified. Typical cases are
budget constraints, when only few tasks $M$ are available or only few
permutations $n$ can be run, and, most importantly, small gains
$\Delta^{k\leftarrow L}(S)$. The last case corresponds to a small $\kappa$ in
\eqref{eq:excitation}. In such cases, we can shrink $\theta$ toward a
Gaussian prior by adding a ridge penalty to the objective. With
$\tau_\alpha,\tau_\beta,\tau_\rho\ge0$ and prior values
$\alpha_k^0,\beta_k^0$, define
\[
R(\theta)=\tau_\alpha\sum_{k\in\Nodes}(\alpha_k-\alpha_k^0)^2
+\tau_\beta\sum_{k\in\Nodes}\|\beta_k-\beta_k^0\|_2^2
+\tau_\rho\sum_{(j,k)\in E}\rho_{jk}^2.
\]
The estimator \eqref{eq:sampled-fit} becomes
\[
\widehat\theta_n\in\argmin_\theta\Bigl\{\sum_{k\in\Nodes}\sum_{\ell=1}^{L-1}
\frac1n\sum_{i=1}^ne_\theta\bigl(\pre_{\Pi_i}(k);k,\ell\bigr)^2+R(\theta)\Bigr\}.
\]

\subsection{Intermediate signals}
\label{app:signals}

Nodes often expose intermediate signals, such as syntax checks or
agreement with a gold intermediate output. Each gives another copy of
the identity \eqref{eq:hybrid-discrepancy} for the same $\theta$. Let
$Y^{(0)}(a)=Z(a)$ be the final score, which is used for every node, and
let $Y^{(r)}(a)$, $r\ge1$, be the intermediate metrics of assignment $a$.
Denote by $\mathcal C_k$ the set of signals $r\ge1$ used for node $k$,
with weights $\omega_{k0}=1$ and $\omega_{kr}\ge0$. On the $M$ tasks,
define
\[
\widehat\Delta^{k\leftarrow\ell,(r)}(S)=\frac1M\sum_{j=1}^M
\bigl[Y_j^{(r)}(a^{S;k\leftarrow\ell})-Y_j^{(r)}(a^S)\bigr],\qquad
\widehat\Delta^{k\leftarrow L,(r)}(S)=\frac1M\sum_{j=1}^M
\bigl[Y_j^{(r)}(a^{S\cup\{k\}})-Y_j^{(r)}(a^S)\bigr].
\]
With $e^{(r)}_\theta(S;k,\ell)=\widehat\Delta^{k\leftarrow\ell,(r)}(S)
-\sigma\bigl(\alpha_k+\beta_k^\top x_\ell+\sum_{j\in S\cap\Parents(k)}\rho_{jk}\bigr)\,\widehat\Delta^{k\leftarrow L,(r)}(S)$, the estimator in \eqref{eq:sampled-fit}
becomes
\[
\widehat\theta_n\in\argmin_\theta\sum_{k\in\Nodes}\sum_{\ell=1}^{L-1}
\frac1n\sum_{i=1}^n\sum_{r\in\{0\}\cup\mathcal C_k}\omega_{kr}\,
e^{(r)}_\theta\bigl(\pre_{\Pi_i}(k);k,\ell\bigr)^2.
\]

\section{Proofs}
\label{app:proofs}

For the sake of clarity, we use the notation $v(S)=G(a^S)$ and
$\widehat v(S)=\widehat G(a^S)$ for the true and estimated gains of the corner $a^S$, and
$p_\theta(k,\ell,c)=P_\theta(B_k=1\mid B_{\Parents(k)}=c,\,a_k=\ell)$ for the probability in \eqref{eq:conditional}.

\subsection{\texorpdfstring{Proof of \cref{prop:hybrid}}{Proof}}

\begin{proof}
By \eqref{eq:mixture} and \eqref{eq:factorization}, for any assignment $a$,
\[
G_\theta(a)=\sum_{b\in\{0,1\}^K}\prod_{j\in\Nodes}
P_\theta\bigl(B_j=b_j\mid B_{\Parents(j)}=b_{\Parents(j)},\,a_j\bigr)\,v(S_b).
\]
Under $a^{S;k\leftarrow\ell}$, every node $j\ne k$ runs $m_L$ if $j\in S$
and $m_0$ otherwise, by \eqref{eq:swap-route}. From the boundary conditions
\eqref{eq:endpoints}, the indicators of these nodes are fixed, and only
$B_k$ remains random:
\[
P_\theta\bigl(B_j=b_j\mid B_{\Parents(j)}=b_{\Parents(j)},\,a_j\bigr)=
\begin{cases}
\Indicator_{b_j=1}, & j\in S,\\
\Indicator_{b_j=0}, & j\notin S\cup\{k\},\\
p_\theta(k,\ell,b_{\Parents(k)})^{b_k}
\bigl(1-p_\theta(k,\ell,b_{\Parents(k)})\bigr)^{1-b_k}, & j=k.
\end{cases}
\]
Since $k\notin\Parents(k)$, the parents of $k$ are fixed nodes, so
$b_{\Parents(k)}=c_k(S)$. Write $p=p_\theta(k,\ell,c_k(S))$. Since the entry of $c_k(S)$ for a parent $j$ is $1$ exactly when $j\in S$, \eqref{eq:conditional} gives $p=\sigma\bigl(\alpha_k+\beta_k^\top x_\ell+\sum_{j\in S\cap\Parents(k)}\rho_{jk}\bigr)$. Every vector $b$ has
probability zero, except the two with $S_b=S$ and $S_b=S\cup\{k\}$,
which have probabilities $1-p$ and $p$, respectively. Therefore, using \eqref{eq:corner-gain},
\[
G_\theta(a^{S;k\leftarrow\ell})
=(1-p)\,v(S)+p\,v(S\cup\{k\})
=v(S)+p\,\Delta^{k\leftarrow L}(S).
\qedhere
\]
\end{proof}

\subsection{\texorpdfstring{Proof of Equation~\eqref{eq:shapley-weights}}{Proof}}

\begin{proof}
Let $k\in\Nodes$ and $S\subseteq\Nodes\setminus\{k\}$. By the definition
of $\pre_\pi(k)$, the nodes before $k$ in $\pi$ are exactly those of $S$
if and only if $k$ is at position $|S|+1$ and the nodes of $S$ fill the
first $|S|$ positions. There are
$|S|!\,(K-|S|-1)!$ such permutations. Since $\Pi$ is uniform on $\mathfrak S_K$, \eqref{eq:weights} gives
\[
\mathbb P\bigl(\pre_\Pi(k)=S\bigr)
=\frac{|S|!\,(K-|S|-1)!}{K!}
=w_k(S).
\qedhere
\]
\end{proof}

\subsection{\texorpdfstring{Proof of Equation~\eqref{eq:additive-prediction}}{Proof}}
\label{app:additive}

By \eqref{eq:full-prediction} with $\widehat G_1(a^{S_b})$ in place of $\widehat G(a^{S_b})$,
\[
\widehat G_1(a)
=\sum_{b\in\{0,1\}^K}P_{\widehat\theta_n}(b\mid a)\,\widehat G_1(a^{S_b})
=\sum_{b\in\{0,1\}^K}P_{\widehat\theta_n}(b\mid a)\sum_{k\in S_b}\widehat\phi_k.
\]
Since $k\in S_b$ if and only if $b_k=1$, we get
\[
\widehat G_1(a)
=\sum_{k\in\Nodes}\widehat\phi_k\sum_{\substack{b\in\{0,1\}^K\\ b_k=1}}
P_{\widehat\theta_n}(b\mid a)
=\sum_{k\in\Nodes}\widehat\phi_k\,P_{\widehat\theta_n}(B_k=1\mid a).
\]
The estimates $\widehat\phi_k$ also sum to the estimated total gain.
Fix a permutation $\pi$ and define $S_t=\{\pi(1),\dots,\pi(t)\}$, with
$S_0=\varnothing$. Then $\pre_\pi(\pi(t))=S_{t-1}$ which implies
$\widehat\Delta^{\pi(t)\leftarrow L}(S_{t-1})=\widehat v(S_t)-\widehat v(S_{t-1})$.
Therefore,
\[
\sum_{k\in\Nodes}\widehat\Delta^{k\leftarrow L}\bigl(\pre_\pi(k)\bigr)
=\sum_{t=1}^K\bigl[\widehat v(S_t)-\widehat v(S_{t-1})\bigr]
=\widehat v(\Nodes)-\widehat v(\varnothing)=\widehat v(\Nodes).
\]
Averaging over $\Pi_1,\dots,\Pi_n$ gives
$\sum_{k\in\Nodes}\widehat\phi_k=\widehat v(\Nodes)$. In particular,
$\widehat G_1(a^{\Nodes})=\widehat v(\Nodes)$.

\subsection{\texorpdfstring{Proof of \cref{prop:permutations}}{Proof}}
\label{app:hoeffding}

\begin{proof}
We condition on the scores $Z_j(a)$ in which case the gains $\widehat\Delta^{k\leftarrow\ell}(S)$
are fixed, and the only random objects are
$\Pi_1,\dots,\Pi_n$.

For $\ell=0$, $a^{S;k\leftarrow0}=a^S$ by \eqref{eq:swap-route}, so
$\widehat\Delta^{k\leftarrow 0}(S)=0$ for all $S$ and
$\bar\Delta_{k0}^{(n)}=\mu_{k0}=0$.

For $0<\ell\le L$, fix $k\in\Nodes$ and let
$X_i=\widehat\Delta^{k\leftarrow\ell}(\pre_{\Pi_i}(k))$ for $i\in[n]$. Since
$\Pi_1,\dots,\Pi_n$ are i.i.d.\ and independent of the scores,
$X_1,\dots,X_n$ are i.i.d. By \eqref{eq:shapley-weights},
\[
\E[X_i]=\sum_{S\subseteq\Nodes\setminus\{k\}}
\mathbb P\bigl(\pre_\Pi(k)=S\bigr)\,\widehat\Delta^{k\leftarrow\ell}(S)
=\sum_{S\subseteq\Nodes\setminus\{k\}}w_k(S)\,\widehat\Delta^{k\leftarrow\ell}(S)
=\mu_{k\ell}.
\]
Since $Z\in[0,1]$, we have $X_i\in[-1,1]$. By Hoeffding's inequality with 
$\bar\Delta_{k\ell}^{(n)}=\frac1n\sum_{i=1}^nX_i$, we get
\[
\mathbb P\bigl(|\bar\Delta_{k\ell}^{(n)}-\mu_{k\ell}|>\epsilon\bigr)
\le2\exp\Bigl(-\frac{2n\epsilon^2}{2^2}\Bigr)=2e^{-n\epsilon^2/2}.
\]
A union bound over the $KL$ pairs $(k,\ell)$ with $k\in\Nodes$ and
$0<\ell\le L$ gives
\[
\mathbb P\Bigl(\max_{k\in\Nodes,\,0\le\ell\le L}
|\bar\Delta_{k\ell}^{(n)}-\mu_{k\ell}|>\epsilon\Bigr)
\le2KL\,e^{-n\epsilon^2/2},
\]
and the right side is at most $\delta$ if and only if
$n\ge2\epsilon^{-2}\log(2KL/\delta)$.
\end{proof}

\subsection{\texorpdfstring{Proof of \cref{thm:uniform-fit}}{Proof}}

\begin{proof}
The proof uses an $\epsilon$-net argument. Let $q=K(L-1)$ be the number of pairs $(k,\ell)$ with $k\in\Nodes$ and
$0<\ell<L$. As in \cref{app:hoeffding}, we condition on the scores, so
the only randomness comes from $\Pi_1,\dots,\Pi_n$.

\emph{Step 1.} Fix a pair $(k,\ell)$. By
\eqref{eq:fit-residual}, $e_\theta(S;k,\ell)$ depends on $\theta$ only
through the vector
\[
p_{k\ell}(\theta)=\bigl(p_\theta(k,\ell,c)\bigr)_{c\in\{0,1\}^{\Parents(k)}}
\in[0,1]^{\{0,1\}^{\Parents(k)}}.
\]
For all $p\in[0,1]^{\{0,1\}^{\Parents(k)}}$, let
$e_p(S;k,\ell)=\widehat\Delta^{k\leftarrow\ell}(S)-p_{c_k(S)}\,\widehat\Delta^{k\leftarrow L}(S)$,
and define
\[
\widehat{\FitLoss}_{k\ell}(p)=\sum_{S\subseteq\Nodes\setminus\{k\}}w_k(S)\,e_p(S;k,\ell)^2,
\qquad
\widehat{\FitLoss}_{k\ell,n}(p)=\frac1n\sum_{i=1}^ne_p\bigl(\pre_{\Pi_i}(k);k,\ell\bigr)^2.
\]
By \eqref{eq:all-sets-fit} and
\eqref{eq:sampled-fit-normalized},
\[
\widehat{\FitLoss}(\theta)=\frac1q\sum_{k\in\Nodes}\sum_{\ell=1}^{L-1}
\widehat{\FitLoss}_{k\ell}\bigl(p_{k\ell}(\theta)\bigr),
\qquad
\widehat{\FitLoss}_n(\theta)=\frac1q\sum_{k\in\Nodes}\sum_{\ell=1}^{L-1}
\widehat{\FitLoss}_{k\ell,n}\bigl(p_{k\ell}(\theta)\bigr).
\]
Hence,
\begin{equation}
\sup_\theta\bigl|\widehat{\FitLoss}_n(\theta)-\widehat{\FitLoss}(\theta)\bigr|
\le\frac1q\sum_{k\in\Nodes}\sum_{\ell=1}^{L-1}\ \sup_{p}
\bigl|\widehat{\FitLoss}_{k\ell,n}(p)-\widehat{\FitLoss}_{k\ell}(p)\bigr|.
\label{eq:pair-reduction}
\end{equation}
Therefore, it suffices to show that each supremum on the right is at most $\epsilon$.

\emph{Step 2.} Let $p,p'\in[0,1]^{\{0,1\}^{\Parents(k)}}$ and
$\widehat Q(a)=\frac1M\sum_{j=1}^MZ_j(a)\in[0,1]$. By the
definitions of $\widehat\Delta^{k\leftarrow\ell}$ and $\widehat\Delta^{k\leftarrow L}$,
\[
e_p(S;k,\ell)=\widehat Q(a^{S;k\leftarrow\ell})
-\bigl[p_{c_k(S)}\,\widehat Q(a^{S\cup\{k\}})+(1-p_{c_k(S)})\,\widehat Q(a^S)\bigr],
\]
so $|e_p(S;k,\ell)|\le1$. Because
$|\widehat\Delta^{k\leftarrow L}(S)|\le1$, we get
\[
\bigl|e_p(S;k,\ell)^2-e_{p'}(S;k,\ell)^2\bigr|
=|p_{c_k(S)}-p'_{c_k(S)}|\,|\widehat\Delta^{k\leftarrow L}(S)|\,|e_p(S;k,\ell)+e_{p'}(S;k,\ell)|
\le2\|p-p'\|_\infty.
\]
Since $\sum_{S\subseteq\Nodes\setminus\{k\}}w_k(S)=1$ by
\eqref{eq:shapley-weights}, it follows that
\[
\bigl|\widehat{\FitLoss}_{k\ell}(p)-\widehat{\FitLoss}_{k\ell}(p')\bigr|\le2\|p-p'\|_\infty,
\qquad
\bigl|\widehat{\FitLoss}_{k\ell,n}(p)-\widehat{\FitLoss}_{k\ell,n}(p')\bigr|\le2\|p-p'\|_\infty.
\]

\emph{Step 3.} Let
$\mathcal G=\{0,1/N_\epsilon,\dots,1\}^{\{0,1\}^{\Parents(k)}}$. Since
$|\Parents(k)|\le D$, we have
$|\mathcal G|\le(N_\epsilon+1)^{2^D}$. For every
$p\in[0,1]^{\{0,1\}^{\Parents(k)}}$, there exists $g\in\mathcal G$ such
that $\|p-g\|_\infty\le1/N_\epsilon$, obtained by rounding each
coordinate of $p$ to the nearest point of $\{0,1/N_\epsilon,\dots,1\}$. Now fix $g\in\mathcal G$. The random variables
$\bigl(e_g(\pre_{\Pi_i}(k);k,\ell)^2\bigr)_{i\in[n]}$ are i.i.d.\ in
$[0,1]$, and by \eqref{eq:shapley-weights},
\[
\E\bigl[\widehat{\FitLoss}_{k\ell,n}(g)\bigr]
=\frac1n\sum_{i=1}^n\E\bigl[e_g\bigl(\pre_{\Pi_i}(k);k,\ell\bigr)^2\bigr]
=\sum_{S\subseteq\Nodes\setminus\{k\}}w_k(S)\,e_g(S;k,\ell)^2
=\widehat{\FitLoss}_{k\ell}(g).
\]
Therefore, by Hoeffding's inequality, we get
\[
\mathbb P\Bigl(\bigl|\widehat{\FitLoss}_{k\ell,n}(g)-\widehat{\FitLoss}_{k\ell}(g)\bigr|>\tfrac\epsilon2\Bigr)
\le2e^{-n\epsilon^2/2}.
\]
By a union bound over the $q$ pairs $(k,\ell)$ and the points of
$\mathcal G$,
\begin{equation}
\mathbb P\Bigl(\max_{\substack{k\in\Nodes\\ 0<\ell<L}}\ \max_{g\in\mathcal G}
\bigl|\widehat{\FitLoss}_{k\ell,n}(g)-\widehat{\FitLoss}_{k\ell}(g)\bigr|>\tfrac\epsilon2\Bigr)
\le2q(N_\epsilon+1)^{2^D}e^{-n\epsilon^2/2}
\le\delta,
\label{eq:grid-union}
\end{equation}
where the last inequality follows from \eqref{eq:uniform-sample-size}.

\emph{Step 4.} On the complement of the event in \eqref{eq:grid-union}, fix a
pair $(k,\ell)$ and $p\in[0,1]^{\{0,1\}^{\Parents(k)}}$, and let
$g\in\mathcal G$ be such that
$\|p-g\|_\infty\le1/N_\epsilon$. By Step 2,
\[
\begin{aligned}
\bigl|\widehat{\FitLoss}_{k\ell,n}(p)-\widehat{\FitLoss}_{k\ell}(p)\bigr|
&\le\bigl|\widehat{\FitLoss}_{k\ell,n}(g)-\widehat{\FitLoss}_{k\ell}(g)\bigr|
+\bigl|\widehat{\FitLoss}_{k\ell,n}(p)-\widehat{\FitLoss}_{k\ell,n}(g)\bigr|
+\bigl|\widehat{\FitLoss}_{k\ell}(p)-\widehat{\FitLoss}_{k\ell}(g)\bigr|\\
&\le\frac\epsilon2+\frac{4}{N_\epsilon}\le\epsilon,
\end{aligned}
\]
where the last inequality follows from $N_\epsilon\ge8/\epsilon$. By
\eqref{eq:pair-reduction}, this proves \eqref{eq:uniform-fit-bound}.
\end{proof}

Since $\widehat\theta_n$ minimizes $\widehat{\FitLoss}_n$, we have
\begin{align*}
\widehat{\FitLoss}(\widehat\theta_n)
&\le\widehat{\FitLoss}_n(\widehat\theta_n)+\epsilon\\
&=\inf_\theta\widehat{\FitLoss}_n(\theta)+\epsilon\\
&\le\inf_\theta\widehat{\FitLoss}(\theta)+2\epsilon,
\end{align*}
which proves \eqref{eq:empirical-oracle}.

\subsection{\texorpdfstring{Proof of \cref{prop:tasks}}{Proof}}
\label{app:task-error}

Let $\widehat Q(a)=\frac1M\sum_{j=1}^MZ_j(a)$ for $a\in\mathcal R$.

\begin{lemma}
\label{lem:task-error}
If $Z_1,\dots,Z_M$ are i.i.d., then with probability at least $1-\delta'$
over the tasks,
\begin{align}
\sup_\theta\bigl|\widehat{\FitLoss}(\theta)-\FitLoss(\theta)\bigr|&\le4b_M,
\label{eq:task-loss}\\
\max_{S\subseteq\Nodes}\bigl|\widehat v(S)-v(S)\bigr|&\le2b_M,
\label{eq:task-corners}\\
\max_{k\in\Nodes}\bigl|\mu_{kL}-\phi_k\bigr|&\le2b_M.
\label{eq:task-shapley}
\end{align}
\end{lemma}

\begin{proof}
For each $a\in\mathcal A$, the scores $Z_1(a),\dots,Z_M(a)$ are i.i.d.\ in
$[0,1]$ with $\E[Z_j(a)]=Q(a)$ for all $j\in[M]$. By Hoeffding's inequality and a union bound
over $\mathcal A$,
\begin{equation}
\mathbb P\Bigl(\max_{a\in\mathcal A}\bigl|\widehat Q(a)-Q(a)\bigr|>b_M\Bigr)
\le2|\mathcal A|\,e^{-2Mb_M^2}=\delta'.
\label{eq:task-event}
\end{equation}
On the complement of the event in \eqref{eq:task-event}, we prove the
three bounds.

By the definitions of $\widehat v$ and $v$, we have
$\widehat v(S)-v(S)=[\widehat Q(a^S)-Q(a^S)]-[\widehat Q(a^\varnothing)-Q(a^\varnothing)]$,
which gives \eqref{eq:task-corners}. Similarly,
$\widehat\Delta^{k\leftarrow L}(S)-\Delta^{k\leftarrow L}(S)
=[\widehat Q(a^{S\cup\{k\}})-Q(a^{S\cup\{k\}})]-[\widehat Q(a^S)-Q(a^S)]$,
so $|\widehat\Delta^{k\leftarrow L}(S)-\Delta^{k\leftarrow L}(S)|\le2b_M$. Since
$\sum_{S\subseteq\Nodes\setminus\{k\}}w_k(S)=1$ by \eqref{eq:shapley-weights},
\[
\bigl|\mu_{kL}-\phi_k\bigr|
\le\sum_{S\subseteq\Nodes\setminus\{k\}}w_k(S)\,\bigl|\widehat\Delta^{k\leftarrow L}(S)-\Delta^{k\leftarrow L}(S)\bigr|
\le2b_M,
\]
which gives \eqref{eq:task-shapley}.

For \eqref{eq:task-loss}, write $p=p_\theta(k,\ell,c_k(S))$. As in Step 2 of
the proof of \cref{thm:uniform-fit},
\[
\begin{aligned}
e_\theta(S;k,\ell)&=\widehat Q(a^{S;k\leftarrow\ell})
-p\,\widehat Q(a^{S\cup\{k\}})-(1-p)\,\widehat Q(a^S)\in[-1,1],\\
\varepsilon_\theta(S;k,\ell)&=Q(a^{S;k\leftarrow\ell})
-p\,Q(a^{S\cup\{k\}})-(1-p)\,Q(a^S)\in[-1,1].
\end{aligned}
\]
Therefore, $|e_\theta(S;k,\ell)-\varepsilon_\theta(S;k,\ell)|\le 2b_M$, and
\[
\bigl|e_\theta(S;k,\ell)^2-\varepsilon_\theta(S;k,\ell)^2\bigr|
=\bigl|e_\theta(S;k,\ell)-\varepsilon_\theta(S;k,\ell)\bigr|\,
\bigl|e_\theta(S;k,\ell)+\varepsilon_\theta(S;k,\ell)\bigr|
\le4b_M.
\]
Averaging over $S$ with the weights $w_k(S)$ and over the $K(L-1)$ pairs
$(k,\ell)$ gives \eqref{eq:task-loss}.
\end{proof}

\begin{proof}[Proof of \cref{prop:tasks}]
Given the scores, the bound of \cref{thm:uniform-fit} holds with probability at least
$1-\delta$, and so does that of \cref{prop:permutations}. The bounds of
\cref{lem:task-error} hold with probability at least $1-\delta'$. Part (i) uses
\cref{thm:uniform-fit,lem:task-error}, and part (ii) uses
\cref{prop:permutations,lem:task-error}. By a union bound, each part holds with
probability at least $1-\delta-\delta'$.

(i) By \eqref{eq:task-loss}, \eqref{eq:empirical-oracle} and
\eqref{eq:task-loss},
\[
\FitLoss(\widehat\theta_n)
\le\widehat{\FitLoss}(\widehat\theta_n)+4b_M
\le\inf_\theta\widehat{\FitLoss}(\theta)+2\epsilon+4b_M
\le\inf_\theta\FitLoss(\theta)+2\epsilon+8b_M.
\]
(ii) Since $\widehat\phi_k=\bar\Delta_{kL}^{(n)}$,
\cref{prop:permutations} and \eqref{eq:task-shapley} give
\[
|\widehat\phi_k-\phi_k|\le|\bar\Delta_{kL}^{(n)}-\mu_{kL}|+|\mu_{kL}-\phi_k|
\le\epsilon+2b_M.
\qedhere
\]
\end{proof}

\subsection{\texorpdfstring{Proof of \cref{prop:additive-bias}}{Proof}}

\begin{proof}
Fix $S\subseteq\Nodes$. Since $v(S)=\sum_{A\subseteq S}d_A$ and
$\phi_k=\sum_{A\ni k}d_A/|A|$, we have
\[
\sum_{k\in S}\phi_k=\sum_{k\in S}\ \sum_{A\ni k}\frac{d_A}{|A|}
=\sum_{\varnothing\ne A\subseteq\Nodes}\frac{|A\cap S|}{|A|}\,d_A.
\]
Therefore,
\begin{equation}
\begin{aligned}
v(S)-\sum_{k\in S}\phi_k
&=\sum_{\varnothing\ne A\subseteq\Nodes}d_A
\Bigl(\Indicator_{A\subseteq S}-\frac{|A\cap S|}{|A|}\Bigr)\\
&=-\sum_{|A|\ge2}d_A\,\frac{|A\cap S|}{|A|}\,\Indicator_{0<|A\cap S|<|A|}.
\end{aligned}
\label{eq:dividend-gap}
\end{equation}
By \eqref{eq:mixture}, $G_\theta(a)=\E_{B\sim P_\theta(\cdot\mid a)}[v(S_B)]$,
and as in \cref{app:additive},
$G_{1,\theta}(a)=\E_{B\sim P_\theta(\cdot\mid a)}\bigl[\sum_{k\in S_B}\phi_k\bigr]$.
Taking $S=S_B$ in \eqref{eq:dividend-gap} and the expectation over $B$
proves \eqref{eq:exact-additive-bias}.

If $0<|A\cap S_B|<|A|$, then $|A\cap S_B|\le|A|-1$, so
\[
0\le\E_{B\sim P_\theta(\cdot\mid a)}
\Bigl[\frac{|A\cap S_B|}{|A|}\,\Indicator_{0<|A\cap S_B|<|A|}\Bigr]
\le\frac{|A|-1}{|A|}.
\]
Therefore,
\[
|G_\theta(a)-G_{1,\theta}(a)|
\le\sum_{|A|\ge2}\frac{|A|-1}{|A|}|d_A|=H,
\]
which gives \eqref{eq:additive-bias-bound}.
\end{proof}

\subsection{\texorpdfstring{Proof of \cref{thm:prediction}}{Proof}}

\begin{proof}
The proof uses a coupling argument. Let $q=K(L-1)$, as in the proof of \cref{thm:uniform-fit}.

\emph{Step 1.} For a pair $(k,\ell)$ with $0<\ell<L$, let
\[
\FitLoss_{k\ell}(\theta)=\sum_{S\subseteq\Nodes\setminus\{k\}}w_k(S)\,
\varepsilon_\theta(S;k,\ell)^2,
\qquad\text{so that}\qquad
\FitLoss(\theta)=\frac1q\sum_{k\in\Nodes}\sum_{\ell=1}^{L-1}\FitLoss_{k\ell}(\theta).
\]
By \eqref{eq:hybrid-discrepancy}, we have:
\[
\varepsilon_{\widehat\theta_n}(S;k,\ell)-\varepsilon_{\theta^\star}(S;k,\ell)
=-\bigl[p_{\widehat\theta_n}(k,\ell,c_k(S))-p_{\theta^\star}(k,\ell,c_k(S))\bigr]\,
\Delta^{k\leftarrow L}(S).
\]
Fix $c\in\{0,1\}^{\Parents(k)}$. Using $(x-y)^2\le2x^2+2y^2$ and summing over the sets $S$ with
$c_k(S)=c$, we get
\[
W_k(c)\,\bigl|p_{\widehat\theta_n}(k,\ell,c)-p_{\theta^\star}(k,\ell,c)\bigr|^2
\le2\bigl[\FitLoss_{k\ell}(\widehat\theta_n)+\FitLoss_{k\ell}(\theta^\star)\bigr].
\]
Let $h_{k\ell}=\max_{c\in\{0,1\}^{\Parents(k)}}
|p_{\widehat\theta_n}(k,\ell,c)-p_{\theta^\star}(k,\ell,c)|$. Since
$W_k(c)\ge\kappa>0$,
\begin{equation}
h_{k\ell}^2\le\frac2\kappa
\bigl[\FitLoss_{k\ell}(\widehat\theta_n)+\FitLoss_{k\ell}(\theta^\star)\bigr].
\label{eq:prob-gap}
\end{equation}

\emph{Step 2.} Fix an assignment $a$. Without loss of generality assume the nodes are ordered in topological order. Let $(U_k)_{k\in\Nodes}$ be i.i.d.\ uniform on
$[0,1]$, and for all $k \in \Nodes$, define

\[
B_k=\Indicator_{U_k\le P_{\widehat\theta_n}(B_k=1\mid B_{\Parents(k)},\,a_k)},
\qquad
B^\star_k=\Indicator_{U_k\le P_{\theta^\star}(B_k=1\mid B^\star_{\Parents(k)},\,a_k)}.
\]

Then $B\sim P_{\widehat\theta_n}(\cdot\mid a)$ and
$B^\star\sim P_{\theta^\star}(\cdot\mid a)$ by \eqref{eq:factorization}.
If $B\ne B^\star$, let $k$ be the first node where they differ. Its
parents agree, so by \eqref{eq:endpoints} $0<a_k<L$, and $U_k$ lies
between $p_{\widehat\theta_n}(k,a_k,c)$ and $p_{\theta^\star}(k,a_k,c)$
for $c=B_{\Parents(k)}$ which holds with probability at most $h_{k,a_k}$. Therefore,
\[
\mathbb P(B\ne B^\star)\le\min\Bigl\{1,\sum_{\substack{k\in\Nodes\\ 0<a_k<L}}h_{k,a_k}\Bigr\}.
\]
\emph{Step 3.} By Cauchy-Schwarz and \eqref{eq:prob-gap}, we get
\[
\sum_{\substack{k\in\Nodes\\ 0<a_k<L}}h_{k,a_k}
\le\Bigl(K\sum_{k\in\Nodes}\sum_{\ell=1}^{L-1}h_{k\ell}^2\Bigr)^{1/2}
\le\Bigl(\frac{2Kq}{\kappa}
\bigl[\FitLoss(\widehat\theta_n)+\FitLoss(\theta^\star)\bigr]\Bigr)^{1/2}.
\]
Therefore, $\mathbb P(B\ne B^\star)\le F/V$.
By \eqref{eq:mixture}, we get
\[
\bigl|G_{\widehat\theta_n}(a)-G_{\theta^\star}(a)\bigr|
=\bigl|\E\bigl[v(S_B)-v(S_{B^\star})\bigr]\bigr|
\le V\,\mathbb P(B\ne B^\star)\le F.
\]

\emph{Step 4.} We have
\[
|\widehat G(a)-G(a)|
\le|\widehat G(a)-G_{\widehat\theta_n}(a)|
+|G_{\widehat\theta_n}(a)-G_{\theta^\star}(a)|
+|G_{\theta^\star}(a)-G(a)|.
\]
By \eqref{eq:full-prediction} and \eqref{eq:mixture},
\[
\begin{aligned}
|\widehat G(a)-G_{\widehat\theta_n}(a)|
&\le\sum_{b\in\{0,1\}^K}P_{\widehat\theta_n}(b\mid a)\,\bigl|\widehat v(S_b)-v(S_b)\bigr|
\le\max_{S\subseteq\Nodes}|\widehat v(S)-v(S)|.
\end{aligned}
\]
Moreover, $|G_{\widehat\theta_n}(a)-G_{\theta^\star}(a)|\le F$
by Step 3, and $|G_{\theta^\star}(a)-G(a)|\le\bar\varepsilon$ by
\eqref{eq:model-error}. This proves \eqref{eq:full-error}. Similarly,
\[
|\widehat G_1(a)-G(a)|
\le|\widehat G_1(a)-G_{1,\widehat\theta_n}(a)|
+|G_{1,\widehat\theta_n}(a)-G_{\widehat\theta_n}(a)|
+|G_{\widehat\theta_n}(a)-G_{\theta^\star}(a)|
+|G_{\theta^\star}(a)-G(a)|.
\]
By \eqref{eq:additive-prediction},
\[
|\widehat G_1(a)-G_{1,\widehat\theta_n}(a)|
=\Bigl|\sum_{k\in\Nodes}(\widehat\phi_k-\phi_k)\,P_{\widehat\theta_n}(B_k=1\mid a)\Bigr|
\le\sum_{k\in\Nodes}|\widehat\phi_k-\phi_k|.
\]
Moreover, $|G_{1,\widehat\theta_n}(a)-G_{\widehat\theta_n}(a)|\le H$
by \eqref{eq:additive-bias-bound}, and the last two terms are bounded as
above.
This proves \eqref{eq:additive-error}.
\end{proof}

\subsection{\texorpdfstring{Proof of \cref{cor:regret}}{Proof}}

\begin{proof}
Let $\bar U=\bar\varepsilon+\sum_{k\in\Nodes}|\widehat\phi_k-\phi_k|+H+F$ be
the right side of \eqref{eq:additive-error}. By \cref{thm:prediction},
$|\widehat G_1(a)-G(a)|\le\bar U$ for all $a\in\mathcal R$. By definition of $\widehat a_\Gamma$ in \eqref{eq:routing}, we have
$\widehat G_1(a_\Gamma^\star)\le\widehat G_1(\widehat a_\Gamma)$. Therefore,
\[
G(a_\Gamma^\star)\le\widehat G_1(a_\Gamma^\star)+\bar U
\le\widehat G_1(\widehat a_\Gamma)+\bar U\le G(\widehat a_\Gamma)+2\bar U.
\qedhere
\]
\end{proof}

\section{Experimental details}
\label{app:protocol}

\subsection{Fitting procedure}
\label{app:fitting}

We solve \eqref{eq:sampled-fit} with the regularizer $R(\theta)$ of \cref{app:regularizer},
with $\alpha_k^0=0$, $\beta_k^0=0$ and $\tau_\alpha=\tau_\beta=\tau_\rho=10^{-6}$. This small
penalty is used to make the optimization more stable, especially when some gains $\widehat\Delta^{k\leftarrow L}(S)$ are close
to $0$. We minimize the objective with a trust-region nonlinear least-squares
solver. 

\subsection{Compute grid}
\label{app:grid}

Every method is fitted on the first $M$ tasks of the training set, for
\[
M\in\{10,15,25,40,60,100,160,250,400,600\}
\]
below the size of the training set, and for the whole training set, which is
$831$ tasks for TAT-QA, $140$ for SWE-bench and $767$ for BIRD-SQL. The
compute of a method fitted on $M$ tasks is $C=Mr$, where $r$ is its
number of distinct assignments per task (\cref{tab:complexity}), with all
$2^K$ corners counted for \CornerFull{}. For the methods fitted
from permutations, $r$ depends on the sampled paths, so we place each point
at $M$ times the mean of $r$ over the $200$ splits. When a method predicts the same gain for every assignment, the rank correlation $\rho$ is undefined, and we leave it out of the mean.
\subsection{Cost convention}
\label{app:cost}

The cost of an assignment is $\Cost(a)=\sum_{k\in\Nodes}\Cost_k(a_k)$, with
\begin{equation}
\Cost_k(\ell)=\bar t_{k\ell}\,s_\ell,
\label{eq:experimental-cost}
\end{equation}
where $\bar t_{k\ell}$ is the mean number of input and output tokens of
node $k$ when it runs $m_\ell$, averaged over all tasks and over all
assignments with $a_k=\ell$, and $s_\ell$ is the number of parameters of
$m_\ell$ in \cref{tab:parameter-counts}. Let $\Cost_{\min}$ and $\Cost_{\max}$ be the minimum and
maximum assignment costs. The four budgets of \eqref{eq:experimental-regret}
are $\Gamma_t=\Cost_{\min}+t(\Cost_{\max}-\Cost_{\min})$ for $t\in\{0.2,0.4,0.6,0.8\}$.

The product $\bar t_{k\ell}s_\ell$ is proportional to the floating-point
operations of node $k$, about $2s_\ell$ per token, and the factor $2$
does not change the budgets. Token use matters even for a fixed model,
since the reasoning effort changes the number of generated tokens.
\Cref{tab:parameter-counts} lists $s_\ell$. We count active parameters
for mixture-of-experts models, except for gpt-oss-20b, which we count at
its $21$B total. This choice does not affect the results:
gpt-oss-20b appears only in the effort ladder, where every node runs the
same model, so $s_\ell$ scales all costs by the same factor.

\begin{table}[t]
\centering
\caption{Parameter counts $s_\ell$, in billions, used in
\eqref{eq:experimental-cost}.}
\label{tab:parameter-counts}
\small
\begin{tabularx}{\linewidth}{@{}l l X@{}}
\toprule
Model & Billions & Count convention\\
\midrule
Qwen3.5 0.8B, 2B, 4B, 9B, 27B & 0.8, 2, 4, 9, 27 & Dense\\
Gemma 3 4B, 12B, 27B & 4, 12, 27 & Dense\\
Ministral-8B, Llama-3.1-8B & 8, 8 & Dense\\
Qwen3-Coder-30B-A3B & 3.3 & Active, 30.5B total\\
gpt-oss-20b & 21 & Total, mixture of experts\\
Kimi K2.6 & 32 & Active, 1T total\\
\bottomrule
\end{tabularx}
\end{table}

\subsection{Model features}
\label{app:features}

On the five-model Qwen3.5 TAT-QA ladder, we compare three choices of the
features $x_\ell$ in \eqref{eq:conditional}: one-hot indicators of the
intermediate models, which is the default, their MMLU-Pro scores, and
their log active parameters (\cref{tab:features}). Each scalar feature
is standardized over the intermediate models. Only the values of the
intermediate models 2B, 4B and 9B enter \eqref{eq:conditional}, since
the boundary conditions \eqref{eq:endpoints} fix the probabilities of
$m_0$ and $m_L$. Both \CornerFull{} and \Corner{} are fitted from three
permutations.

\begin{table}[t]
\centering
\caption{Qwen3.5 feature values. Parameter counts are in billions.}
\label{tab:features}
\small
\begin{tabular}{@{}lrrrrr@{}}
\toprule
Model size & 0.8B & 2B & 4B & 9B & 27B\\
\midrule
MMLU-Pro & 42.3 & 66.5 & 79.1 & 82.5 & 86.1\\
Log active parameters & -0.22 & 0.69 & 1.39 & 2.20 & 3.30\\
\bottomrule
\end{tabular}
\end{table}

\begin{figure}[t]
\centering
\includegraphics[width=\linewidth]{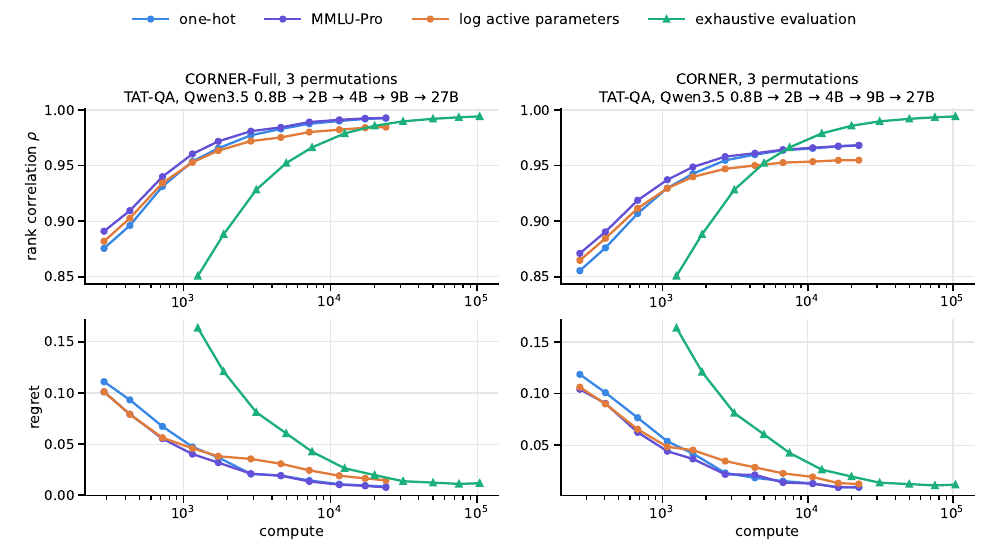}
\caption{Model features on TAT-QA with five Qwen3.5 models:
\CornerFull{} (left) and \Corner{} (right), both fitted from three permutations. Rank
correlation $\rho$ (top, higher is better) and regret (bottom, lower is
better) against compute. Each point is the mean over $200$ random
splits.}
\label{fig:features}
\end{figure}

\Cref{fig:features} compares the three choices. MMLU-Pro improves the rank correlation at every compute and lowers the regret at most of them, for both estimators. Log active
parameters lower the regret at low compute, but rank the assignments less
well and have a higher regret at larger compute.

\subsection{Comparison at equal compute}
\label{app:method-table}

\Cref{tab:methods} reports the rank correlation $\rho$ and the regret of each method at
four compute values $C$, on every ladder except the mixed-family one. We average each
metric over the $200$ splits at every point of the compute grid (\cref{app:grid}). When
$C$ is not a grid point of a method, we interpolate these averages linearly in $\log C$
between the two grid points around $C$. A method has no value at $C$ when $C$ lies
outside its compute range, from $M=10$ tasks to the whole training set
(\cref{app:grid}).

At $C=500$, a variant fitted from one permutation has the highest $\rho$ on every
ladder. At $C\le1{,}000$, \Corner{} has the highest $\rho$ on the reasoning-effort
ladder, the ladder with Kimi K2.6 and BIRD-SQL, and \CornerFull{} on the
Qwen3.5 and Gemma 3 size ladders and SWE-bench. At $C=10{,}000$, SWE-bench has no
value, since its training set has only $140$ tasks. On the other ladders, \CornerFull{}
has the highest $\rho$, except on the reasoning-effort ladder, where \Corner{}
with three permutations is slightly ahead. Exhaustive evaluation never has the highest
$\rho$ or the lowest regret.

\begin{table}[t]
\centering
\caption{Rank correlation $\rho$ and regret \eqref{eq:experimental-regret} of each method
at four compute values $C$. In each column and compute block,
the best value is in bold and the second best is underlined. The last column counts the
ladders where the method is best. A dash means that the method has no point at $C$.}
\label{tab:methods}
\footnotesize
\setlength{\tabcolsep}{2.8pt}
\renewcommand{\arraystretch}{0.95}
\setlength{\aboverulesep}{0.3ex}
\setlength{\belowrulesep}{0.5ex}
\begin{tabular}{@{}rlccccccc@{}}
\toprule
& & \multicolumn{4}{c}{TAT-QA} & SWE-bench & BIRD-SQL & \\
\cmidrule(lr){3-6}\cmidrule(lr){7-7}\cmidrule(lr){8-8}
Compute & Method & \begin{tabular}[b]{@{}c@{}}Qwen3.5\\0.8B $\to$ 27B\end{tabular} & \begin{tabular}[b]{@{}c@{}}Gemma 3\\4B $\to$ 27B\end{tabular} &
\begin{tabular}[b]{@{}c@{}}gpt-oss-20b\\low $\to$ high\end{tabular} & \begin{tabular}[b]{@{}c@{}}Qwen3.5 9B, 27B\\$\to$ Kimi K2.6\end{tabular} &
\begin{tabular}[b]{@{}c@{}}Qwen3.5 4B, 9B\\Coder, 27B\end{tabular} & \begin{tabular}[b]{@{}c@{}}Qwen3.5\\4B $\to$ 27B\end{tabular} & \# best\\
& number of models & 5 & 3 & 3 & 3 & 4 & 3 & \\
\midrule
\multicolumn{9}{c}{\textbf{Rank correlation $\rho$ (higher is better)}}\\
\midrule
\multirow{6}{*}{500} & \cellcolor{exh}exhaustive evaluation & \cellcolor{exh}-- & \cellcolor{exh}0.804 & \cellcolor{exh}0.449 & \cellcolor{exh}0.465 & \cellcolor{exh}-- & \cellcolor{exh}-- & \cellcolor{exh}0\\
 & \cellcolor{full}\CornerFull{}, all sets & \cellcolor{full}0.903 & \cellcolor{full}0.884 & \cellcolor{full}0.586 & \cellcolor{full}0.590 & \cellcolor{full}0.591 & \cellcolor{full}0.387 & \cellcolor{full}0\\
 & \cellcolor{full}\CornerFull{}, 1 permutation & \cellcolor{full}\textbf{0.912} & \cellcolor{full}\textbf{0.913} & \cellcolor{full}\underline{0.666} & \cellcolor{full}\underline{0.714} & \cellcolor{full}\textbf{0.675} & \cellcolor{full}\underline{0.497} & \cellcolor{full}3\\
 & \cellcolor{full}\CornerFull{}, 3 permutations & \cellcolor{full}\underline{0.906} & \cellcolor{full}0.896 & \cellcolor{full}0.627 & \cellcolor{full}0.648 & \cellcolor{full}0.630 & \cellcolor{full}0.458 & \cellcolor{full}0\\
 & \cellcolor{corner}\Corner{}, 1 permutation & \cellcolor{corner}0.874 & \cellcolor{corner}\underline{0.900} & \cellcolor{corner}\textbf{0.677} & \cellcolor{corner}\textbf{0.738} & \cellcolor{corner}\underline{0.666} & \cellcolor{corner}\textbf{0.558} & \cellcolor{corner}3\\
 & \cellcolor{corner}\Corner{}, 3 permutations & \cellcolor{corner}0.889 & \cellcolor{corner}0.890 & \cellcolor{corner}0.640 & \cellcolor{corner}0.672 & \cellcolor{corner}0.622 & \cellcolor{corner}0.480 & \cellcolor{corner}0\\
\cmidrule{2-9}
\multirow{6}{*}{1,000} & \cellcolor{exh}exhaustive evaluation & \cellcolor{exh}-- & \cellcolor{exh}0.870 & \cellcolor{exh}0.573 & \cellcolor{exh}0.595 & \cellcolor{exh}0.502 & \cellcolor{exh}0.342 & \cellcolor{exh}0\\
 & \cellcolor{full}\CornerFull{}, all sets & \cellcolor{full}\underline{0.942} & \cellcolor{full}0.921 & \cellcolor{full}0.703 & \cellcolor{full}0.734 & \cellcolor{full}0.675 & \cellcolor{full}0.491 & \cellcolor{full}0\\
 & \cellcolor{full}\CornerFull{}, 1 permutation & \cellcolor{full}0.938 & \cellcolor{full}\textbf{0.938} & \cellcolor{full}\underline{0.756} & \cellcolor{full}\underline{0.803} & \cellcolor{full}\textbf{0.731} & \cellcolor{full}0.617 & \cellcolor{full}2\\
 & \cellcolor{full}\CornerFull{}, 3 permutations & \cellcolor{full}\textbf{0.947} & \cellcolor{full}\underline{0.928} & \cellcolor{full}0.733 & \cellcolor{full}0.774 & \cellcolor{full}0.696 & \cellcolor{full}0.570 & \cellcolor{full}1\\
 & \cellcolor{corner}\Corner{}, 1 permutation & \cellcolor{corner}0.897 & \cellcolor{corner}0.927 & \cellcolor{corner}\textbf{0.766} & \cellcolor{corner}\textbf{0.813} & \cellcolor{corner}\underline{0.721} & \cellcolor{corner}\textbf{0.674} & \cellcolor{corner}3\\
 & \cellcolor{corner}\Corner{}, 3 permutations & \cellcolor{corner}0.926 & \cellcolor{corner}0.923 & \cellcolor{corner}0.743 & \cellcolor{corner}0.792 & \cellcolor{corner}0.698 & \cellcolor{corner}\underline{0.619} & \cellcolor{corner}0\\
\cmidrule{2-9}
\multirow{6}{*}{3,000} & \cellcolor{exh}exhaustive evaluation & \cellcolor{exh}0.925 & \cellcolor{exh}0.931 & \cellcolor{exh}0.748 & \cellcolor{exh}0.780 & \cellcolor{exh}0.638 & \cellcolor{exh}0.524 & \cellcolor{exh}0\\
 & \cellcolor{full}\CornerFull{}, all sets & \cellcolor{full}\underline{0.976} & \cellcolor{full}0.955 & \cellcolor{full}0.815 & \cellcolor{full}0.860 & \cellcolor{full}\textbf{0.748} & \cellcolor{full}0.690 & \cellcolor{full}1\\
 & \cellcolor{full}\CornerFull{}, 1 permutation & \cellcolor{full}0.971 & \cellcolor{full}\textbf{0.958} & \cellcolor{full}\underline{0.823} & \cellcolor{full}\textbf{0.901} & \cellcolor{full}-- & \cellcolor{full}0.792 & \cellcolor{full}2\\
 & \cellcolor{full}\CornerFull{}, 3 permutations & \cellcolor{full}\textbf{0.978} & \cellcolor{full}\underline{0.956} & \cellcolor{full}0.820 & \cellcolor{full}0.878 & \cellcolor{full}\underline{0.747} & \cellcolor{full}0.760 & \cellcolor{full}1\\
 & \cellcolor{corner}\Corner{}, 1 permutation & \cellcolor{corner}0.927 & \cellcolor{corner}0.949 & \cellcolor{corner}\textbf{0.834} & \cellcolor{corner}\underline{0.894} & \cellcolor{corner}-- & \cellcolor{corner}\textbf{0.824} & \cellcolor{corner}2\\
 & \cellcolor{corner}\Corner{}, 3 permutations & \cellcolor{corner}0.956 & \cellcolor{corner}0.945 & \cellcolor{corner}0.822 & \cellcolor{corner}0.892 & \cellcolor{corner}-- & \cellcolor{corner}\underline{0.798} & \cellcolor{corner}0\\
\cmidrule{2-9}
\multirow{6}{*}{10,000} & \cellcolor{exh}exhaustive evaluation & \cellcolor{exh}0.973 & \cellcolor{exh}0.959 & \cellcolor{exh}0.846 & \cellcolor{exh}0.895 & \cellcolor{exh}-- & \cellcolor{exh}0.752 & \cellcolor{exh}0\\
 & \cellcolor{full}\CornerFull{}, all sets & \cellcolor{full}\textbf{0.990} & \cellcolor{full}\textbf{0.971} & \cellcolor{full}0.859 & \cellcolor{full}\underline{0.928} & \cellcolor{full}-- & \cellcolor{full}0.853 & \cellcolor{full}2\\
 & \cellcolor{full}\CornerFull{}, 1 permutation & \cellcolor{full}0.987 & \cellcolor{full}-- & \cellcolor{full}-- & \cellcolor{full}-- & \cellcolor{full}-- & \cellcolor{full}\textbf{0.897} & \cellcolor{full}1\\
 & \cellcolor{full}\CornerFull{}, 3 permutations & \cellcolor{full}\underline{0.989} & \cellcolor{full}\underline{0.970} & \cellcolor{full}\underline{0.864} & \cellcolor{full}\textbf{0.935} & \cellcolor{full}-- & \cellcolor{full}0.877 & \cellcolor{full}1\\
 & \cellcolor{corner}\Corner{}, 1 permutation & \cellcolor{corner}0.940 & \cellcolor{corner}-- & \cellcolor{corner}-- & \cellcolor{corner}-- & \cellcolor{corner}-- & \cellcolor{corner}-- & \cellcolor{corner}0\\
 & \cellcolor{corner}\Corner{}, 3 permutations & \cellcolor{corner}0.965 & \cellcolor{corner}0.955 & \cellcolor{corner}\textbf{0.865} & \cellcolor{corner}\underline{0.928} & \cellcolor{corner}-- & \cellcolor{corner}\underline{0.891} & \cellcolor{corner}1\\
\midrule
\multicolumn{9}{c}{\textbf{Regret (lower is better)}}\\
\midrule
\multirow{6}{*}{500} & \cellcolor{exh}exhaustive evaluation & \cellcolor{exh}-- & \cellcolor{exh}0.119 & \cellcolor{exh}0.320 & \cellcolor{exh}0.186 & \cellcolor{exh}-- & \cellcolor{exh}-- & \cellcolor{exh}0\\
 & \cellcolor{full}\CornerFull{}, all sets & \cellcolor{full}\underline{0.089} & \cellcolor{full}0.067 & \cellcolor{full}0.280 & \cellcolor{full}0.140 & \cellcolor{full}0.257 & \cellcolor{full}0.368 & \cellcolor{full}0\\
 & \cellcolor{full}\CornerFull{}, 1 permutation & \cellcolor{full}0.099 & \cellcolor{full}\textbf{0.058} & \cellcolor{full}0.208 & \cellcolor{full}\textbf{0.086} & \cellcolor{full}\underline{0.186} & \cellcolor{full}0.269 & \cellcolor{full}2\\
 & \cellcolor{full}\CornerFull{}, 3 permutations & \cellcolor{full}\textbf{0.086} & \cellcolor{full}\underline{0.065} & \cellcolor{full}0.246 & \cellcolor{full}0.110 & \cellcolor{full}0.227 & \cellcolor{full}0.296 & \cellcolor{full}1\\
 & \cellcolor{corner}\Corner{}, 1 permutation & \cellcolor{corner}0.131 & \cellcolor{corner}0.075 & \cellcolor{corner}\textbf{0.183} & \cellcolor{corner}\underline{0.102} & \cellcolor{corner}\textbf{0.183} & \cellcolor{corner}\textbf{0.227} & \cellcolor{corner}3\\
 & \cellcolor{corner}\Corner{}, 3 permutations & \cellcolor{corner}0.091 & \cellcolor{corner}0.075 & \cellcolor{corner}\underline{0.197} & \cellcolor{corner}0.114 & \cellcolor{corner}0.222 & \cellcolor{corner}\underline{0.242} & \cellcolor{corner}0\\
\cmidrule{2-9}
\multirow{6}{*}{1,000} & \cellcolor{exh}exhaustive evaluation & \cellcolor{exh}-- & \cellcolor{exh}0.072 & \cellcolor{exh}0.246 & \cellcolor{exh}0.140 & \cellcolor{exh}0.285 & \cellcolor{exh}0.382 & \cellcolor{exh}0\\
 & \cellcolor{full}\CornerFull{}, all sets & \cellcolor{full}\underline{0.058} & \cellcolor{full}\underline{0.047} & \cellcolor{full}0.194 & \cellcolor{full}0.079 & \cellcolor{full}0.187 & \cellcolor{full}0.287 & \cellcolor{full}0\\
 & \cellcolor{full}\CornerFull{}, 1 permutation & \cellcolor{full}0.078 & \cellcolor{full}\textbf{0.043} & \cellcolor{full}0.164 & \cellcolor{full}\textbf{0.058} & \cellcolor{full}\textbf{0.150} & \cellcolor{full}0.211 & \cellcolor{full}3\\
 & \cellcolor{full}\CornerFull{}, 3 permutations & \cellcolor{full}\textbf{0.053} & \cellcolor{full}\textbf{0.043} & \cellcolor{full}0.176 & \cellcolor{full}\underline{0.063} & \cellcolor{full}0.168 & \cellcolor{full}0.239 & \cellcolor{full}2\\
 & \cellcolor{corner}\Corner{}, 1 permutation & \cellcolor{corner}0.087 & \cellcolor{corner}0.055 & \cellcolor{corner}\textbf{0.153} & \cellcolor{corner}0.075 & \cellcolor{corner}\underline{0.155} & \cellcolor{corner}\textbf{0.171} & \cellcolor{corner}2\\
 & \cellcolor{corner}\Corner{}, 3 permutations & \cellcolor{corner}\underline{0.058} & \cellcolor{corner}0.048 & \cellcolor{corner}\underline{0.155} & \cellcolor{corner}0.070 & \cellcolor{corner}0.156 & \cellcolor{corner}\underline{0.185} & \cellcolor{corner}0\\
\cmidrule{2-9}
\multirow{6}{*}{3,000} & \cellcolor{exh}exhaustive evaluation & \cellcolor{exh}0.084 & \cellcolor{exh}0.032 & \cellcolor{exh}0.173 & \cellcolor{exh}0.077 & \cellcolor{exh}0.183 & \cellcolor{exh}0.259 & \cellcolor{exh}0\\
 & \cellcolor{full}\CornerFull{}, all sets & \cellcolor{full}0.025 & \cellcolor{full}\underline{0.021} & \cellcolor{full}0.139 & \cellcolor{full}0.039 & \cellcolor{full}\textbf{0.136} & \cellcolor{full}0.184 & \cellcolor{full}1\\
 & \cellcolor{full}\CornerFull{}, 1 permutation & \cellcolor{full}0.037 & \cellcolor{full}0.023 & \cellcolor{full}\underline{0.137} & \cellcolor{full}\textbf{0.031} & \cellcolor{full}-- & \cellcolor{full}\underline{0.139} & \cellcolor{full}1\\
 & \cellcolor{full}\CornerFull{}, 3 permutations & \cellcolor{full}\textbf{0.021} & \cellcolor{full}\textbf{0.020} & \cellcolor{full}0.138 & \cellcolor{full}\underline{0.033} & \cellcolor{full}\underline{0.142} & \cellcolor{full}0.160 & \cellcolor{full}2\\
 & \cellcolor{corner}\Corner{}, 1 permutation & \cellcolor{corner}0.039 & \cellcolor{corner}0.029 & \cellcolor{corner}\textbf{0.133} & \cellcolor{corner}0.044 & \cellcolor{corner}-- & \cellcolor{corner}0.140 & \cellcolor{corner}1\\
 & \cellcolor{corner}\Corner{}, 3 permutations & \cellcolor{corner}\underline{0.022} & \cellcolor{corner}0.029 & \cellcolor{corner}\textbf{0.133} & \cellcolor{corner}0.039 & \cellcolor{corner}-- & \cellcolor{corner}\textbf{0.138} & \cellcolor{corner}2\\
\cmidrule{2-9}
\multirow{6}{*}{10,000} & \cellcolor{exh}exhaustive evaluation & \cellcolor{exh}0.033 & \cellcolor{exh}0.018 & \cellcolor{exh}0.109 & \cellcolor{exh}0.043 & \cellcolor{exh}-- & \cellcolor{exh}0.169 & \cellcolor{exh}0\\
 & \cellcolor{full}\CornerFull{}, all sets & \cellcolor{full}\textbf{0.011} & \cellcolor{full}\textbf{0.008} & \cellcolor{full}0.111 & \cellcolor{full}\underline{0.031} & \cellcolor{full}-- & \cellcolor{full}0.116 & \cellcolor{full}2\\
 & \cellcolor{full}\CornerFull{}, 1 permutation & \cellcolor{full}\textbf{0.011} & \cellcolor{full}-- & \cellcolor{full}-- & \cellcolor{full}-- & \cellcolor{full}-- & \cellcolor{full}\textbf{0.102} & \cellcolor{full}2\\
 & \cellcolor{full}\CornerFull{}, 3 permutations & \cellcolor{full}\underline{0.012} & \cellcolor{full}\underline{0.009} & \cellcolor{full}\underline{0.108} & \cellcolor{full}\textbf{0.028} & \cellcolor{full}-- & \cellcolor{full}\underline{0.108} & \cellcolor{full}1\\
 & \cellcolor{corner}\Corner{}, 1 permutation & \cellcolor{corner}0.016 & \cellcolor{corner}-- & \cellcolor{corner}-- & \cellcolor{corner}-- & \cellcolor{corner}-- & \cellcolor{corner}-- & \cellcolor{corner}0\\
 & \cellcolor{corner}\Corner{}, 3 permutations & \cellcolor{corner}0.013 & \cellcolor{corner}0.021 & \cellcolor{corner}\textbf{0.093} & \cellcolor{corner}0.036 & \cellcolor{corner}-- & \cellcolor{corner}0.122 & \cellcolor{corner}1\\
\bottomrule
\end{tabular}

\end{table}

\subsection{Details of Figure 1}
\label{app:summary}

\Cref{fig:summary} shows the regret of \Corner{} fitted from three
permutations and of exhaustive evaluation, from the same runs as
\cref{fig:results-main,fig:synth-regret}. The three benchmarks use the Qwen3.5
ladders of \cref{tab:ladders}: TAT-QA with Qwen3.5 0.8B, 2B, 4B, 9B and 27B,
SWE-bench with Qwen3.5 4B, 9B, Qwen3-Coder-30B-A3B and Qwen3.5 27B, and BIRD-SQL
with Qwen3.5 4B, 9B and 27B. Panel \stepnum{4} is the synthetic workflow with
$K=20$ nodes and $L+1=5$ models, averaged over the four regimes
(\cref{sec:synthetic}). Each double arrow sits at a regret $r$ reached by both
curves: $r=0.065$, $0.25$, $0.23$ and $0.02$. Its label is the ratio of the
compute at which exhaustive evaluation first reaches $r$ to the compute at which
\Corner{} first reaches $r$, both read by linear interpolation in $\log C$.

\subsection{Rank correlation and regret}
\label{app:rho-regret}

\begin{figure}[t]
\centering
\includegraphics[width=\linewidth]{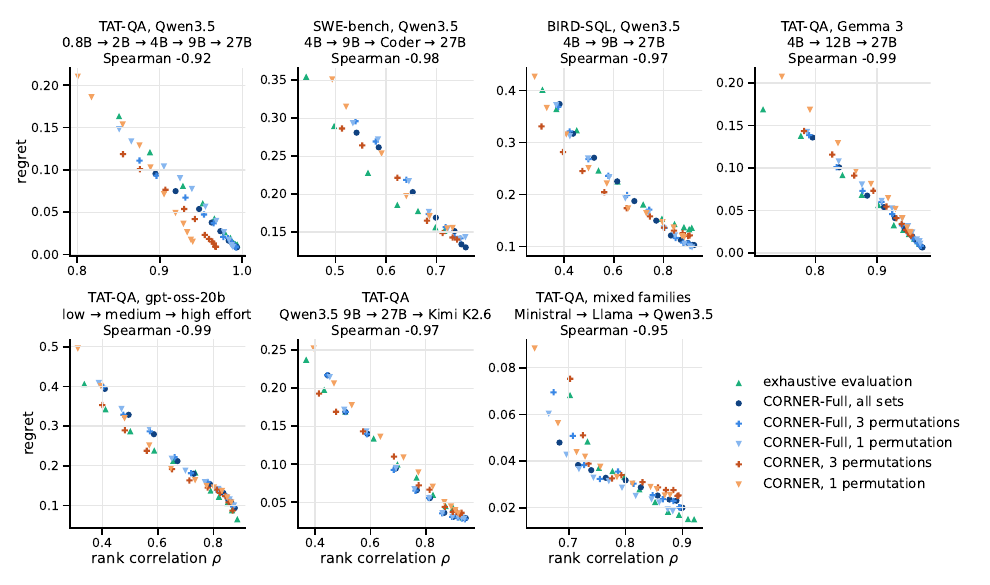}
\caption{\textbf{Ranking well and choosing well go together.} Mean regret
against mean rank correlation $\rho$, one point per method and number of tasks
$M$, with the Spearman correlation of each ladder in its title.}
\label{fig:rho-regret}
\end{figure}

\Cref{fig:rho-regret} plots the regret against the rank correlation $\rho$ of
every method at every number of tasks $M$. On every ladder, a higher $\rho$ goes
with a lower regret, with a Spearman correlation between $-0.92$ and $-0.99$.

\section{Synthetic workflows}
\label{app:synthetic}

\paragraph{Workflows.} The nodes $1,\ldots,K$ are in topological order, and
node $K$ gives the final score. In a chain, the edges are $(k-1,k)$ for
$k\ge2$. With extra edges, each node $k\ge3$ also gets one parent drawn
uniformly from $\{1,\ldots,k-2\}$.

\paragraph{Latent data generating process.} For each node, we draw $\alpha_k$ from a standard
normal and $\beta_k$ uniformly from $[2,6]$, and for each edge, $\rho_{jk}$
uniformly from $[0,2]$. Under an assignment $a$, the state $B_k$ is $0$ for
$m_0$, $1$ for $m_L$, and for $0<\ell<L$,
\[
P\bigl(B_k=1\mid B_{\Parents(k)}=c,\,a_k=\ell\bigr)
=\sigma\Bigl(\alpha_k+\beta_k\bigl(\tfrac{\ell}{L}-\tfrac12\bigr)
+\sum_{j\in\Parents(k)}\rho_{jk}c_j\Bigr).
\]
The score is $Z=1$ with probability $z_0+v^\star(S_B)$, where $z_0=0.2$ and
\[
v^\star(S)=(1-z_0)\Bigl[(1-\gamma)\sum_{k\in S}w_k
+\gamma\sum_{(j,k)\in E:\,j,k\in S}u_{jk}\Bigr],
\]
with $\gamma=0.3$ and the weights $(w_k)$ and $(u_{jk})$ drawn from flat
Dirichlet distributions. The gains then follow the mixture
\eqref{eq:mixture}, with $G(a^S)=v^\star(S)$. The terms on pairs of nodes make
$v^\star$ non-additive, so the first-order approximation of \Corner{} still has an
error on these datasets.

\paragraph{Mechanistic data generating process.} Each task $j$ has a difficulty $u_j$ drawn
from a standard normal and shared by all nodes. Node $k$ with model $m_\ell$
succeeds with probability
\[
\sigma\Bigl(s_0+\eta_k\tfrac{\ell}{L}-u_j-\lambda_k n_k\Bigr),
\]
where $n_k$ is the number of parents of $k$ that failed, $s_0=-1.5$, and
$\eta_k$ and $\lambda_k$ are drawn uniformly from $[2,4]$ and $[1,3]$. The
score is $Z=1$ when node $K$ succeeds. The scores are not a mixture of the
corner scores, so the latent model is not exact.

\paragraph{Gain and cost.} We redraw a dataset until $G(a^{\Nodes})\ge0.05$. We estimate the
true gain $G(a)$ of every assignment by the difference between the mean scores of $a$ and $a^\varnothing$ on the $20{,}000$ tasks of the test set. When
$(L+1)^K\le2{,}000$, the metrics use every assignment. Otherwise, they use the
$L+1$ assignments that run one model at every node and $2{,}000$ assignments
drawn uniformly. Every node has the cost $\Cost_k(\ell)=32^{\ell/L}$, so $m_L$
costs $32$ times $m_0$, and the budgets are those of \cref{app:cost}.

\begin{figure}[t]
\centering
\includegraphics[width=\linewidth]{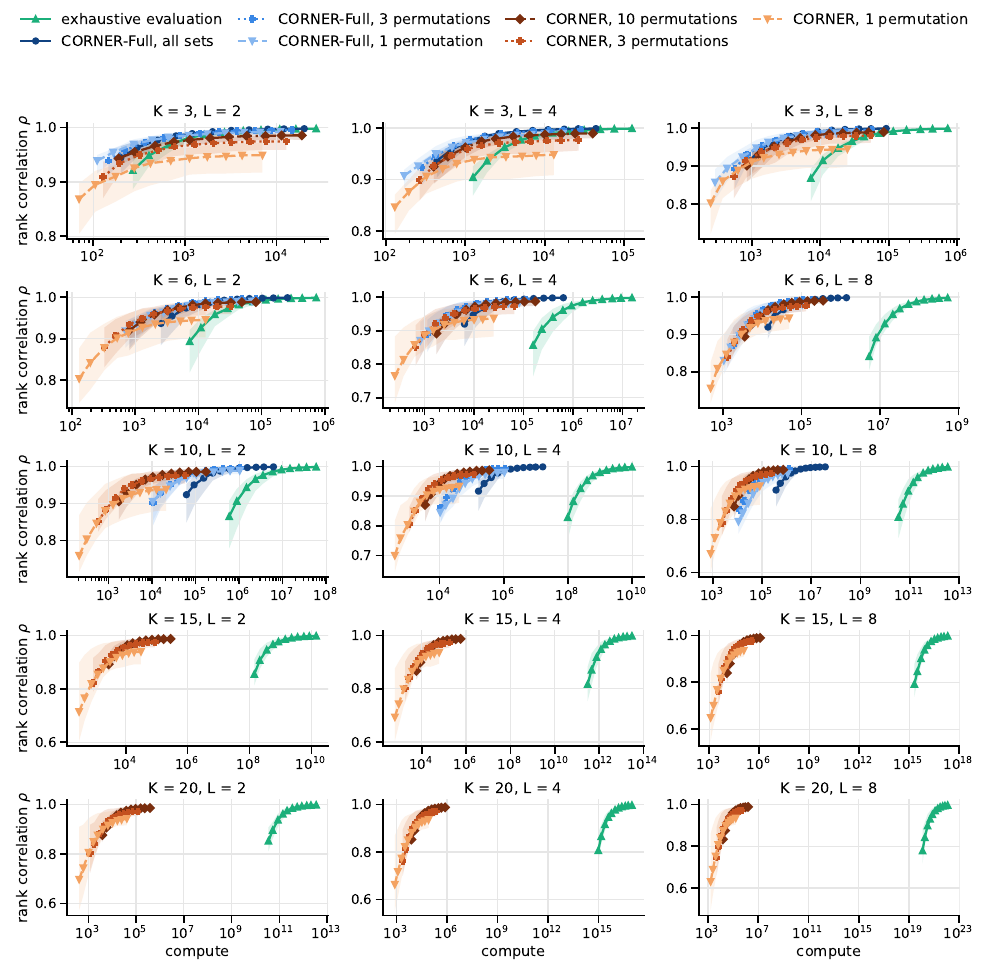}
\caption{Rank correlation $\rho$ (higher is better) against compute on
synthetic workflows with $K$ nodes (rows) and $L+1$ models (columns). Each
line is the mean over the four regimes of the mean over $50$ datasets. The band
goes from the lowest to the highest regime.}
\label{fig:synth-rho}
\end{figure}

\paragraph{Methods.} The methods are fitted as in \cref{app:fitting}, with
one-hot features, on
\[
M\in\{10,15,25,40,60,100,160,250,400,600,1000\}
\]
tasks. \Corner{} is fitted from $n\in\{1,3,10\}$ permutations, and \CornerFull{} from $n\in\{1,3\}$ permutations and with all sets, up to $K=10$. With up to $20$ nodes, the predictions cannot sum over all $2^K$
states $b$. We estimate $P_{\widehat\theta_n}(B\mid a)$ from $16{,}384$ draws of
$B$ along the DAG, with the same draws for all assignments. 
\Cref{fig:synth-rho} shows that the rank correlation follows
the same pattern as the regret in \cref{fig:synth-regret}.

\end{document}